%% file: main.tex
\pdfoutput=1
\documentclass{article}

\usepackage{iclr2027_conference}
\iclrfinalcopy
\usepackage{times}
\usepackage{amsmath,amssymb,amsfonts}
\usepackage{booktabs}
\usepackage{multirow}
\usepackage{array}
\usepackage{tabularx}
\usepackage{longtable}
\usepackage{graphicx}
\usepackage{xcolor}
\usepackage{colortbl}
\usepackage{pifont}
\usepackage{url}
\usepackage{microtype}
\usepackage{enumitem}
\usepackage{float}
\usepackage{adjustbox}
\usepackage{wrapfig}
\usepackage{needspace}
\usepackage{capt-of}
\usepackage{listings}
\usepackage{tcolorbox}
\tcbuselibrary{listings,breakable,skins}
\usepackage{hyperref}
\usepackage{etoc}
\usepackage{etoolbox}

\AtBeginEnvironment{table}{\setlength{\abovecaptionskip}{3pt}\setlength{\belowcaptionskip}{0pt}}
\AtBeginEnvironment{table*}{\setlength{\abovecaptionskip}{3pt}\setlength{\belowcaptionskip}{0pt}}
\AtBeginEnvironment{figure}{\setlength{\abovecaptionskip}{2pt}\setlength{\belowcaptionskip}{0pt}}
\AtBeginEnvironment{figure*}{\setlength{\abovecaptionskip}{2pt}\setlength{\belowcaptionskip}{0pt}}
\AtBeginEnvironment{wrapfigure}{\setlength{\abovecaptionskip}{2pt}\setlength{\belowcaptionskip}{0pt}}

\definecolor{citationblue}{RGB}{25,118,172}
\definecolor{crossrefred}{RGB}{190,38,45}
\hypersetup{
  colorlinks=true,
  linkcolor=crossrefred,
  citecolor=citationblue,
  urlcolor=citationblue,
  pdfborder={0 0 0},
  pdftitle={Seeing Is Not Judging: Evidence-Grounded Evaluation of Multimodal Models for Professional Preschool Environment Assessment},
  pdfauthor={Xingming Li, Zhuoyan Dai, Ying Yu, Yixuan Cheng, Qingyong Hu, Runke Huang}
}

\definecolor{modelgroupblue}{RGB}{239,246,252}
\definecolor{hdrprint}{HTML}{DEE9F5}
\definecolor{hdrbooks}{HTML}{F8DCC0}
\definecolor{hdrwriting}{HTML}{E4DFF2}
\definecolor{hdrmath}{HTML}{F9EFD6}
\definecolor{hdrnatmat}{HTML}{D2E6BC}
\definecolor{hdrnatsci}{HTML}{CAE2E4}
\definecolor{hdroverall}{HTML}{ECECEC}
\definecolor{peveP}{RGB}{59,130,196}
\definecolor{peveE}{RGB}{232,163,60}
\definecolor{peveV}{RGB}{224,106,78}
\definecolor{peveEE}{RGB}{76,175,122}
\definecolor{tintblue}{RGB}{232,241,251}
\definecolor{tintorange}{RGB}{253,243,225}
\definecolor{tintred}{RGB}{252,233,227}

\newcolumntype{C}[1]{>{\centering\arraybackslash}p{#1}}
\newcolumntype{D}{>{\centering\arraybackslash}p{3.1em}}
\newcommand{\hdrtile}[2]{\multicolumn{2}{c}{\cellcolor{#1}\rule[-3.2pt]{0pt}{9pt}\textbf{#2}}}
\newcommand{\pevesc}{\texorpdfstring{\leavevmode{\color{peveP}P}{\color{peveE}E}{\color{peveV}V}{\color{peveEE}A}-Bench}{PEVA-Bench}}
\newcommand{\cmark}{\textcolor{green!60!black}{\ding{51}}}
\newcommand{\xmark}{\textcolor{red!70!black}{\ding{55}}}
\newcommand{\pmark}{\textcolor{orange!85!black}{\ensuremath{\blacktriangle}}}

\definecolor{promptblue}{HTML}{41668F}
\definecolor{promptblueback}{HTML}{FAFBFC}
\definecolor{promptteal}{HTML}{24857A}
\definecolor{prompttealback}{HTML}{F9FCFC}
\definecolor{promptpurple}{HTML}{63588F}
\definecolor{promptpurpleback}{HTML}{FBFAFC}
\definecolor{promptamber}{HTML}{C38B2D}
\definecolor{promptamberback}{HTML}{FDFBF7}
\definecolor{promptvar}{HTML}{4C78A8}

\newcommand{\setpromptcolor}[1]{%
  \colorlet{promptaccent}{prompt#1}\colorlet{promptback}{prompt#1back}}
\setpromptcolor{blue}

\newtcolorbox{pevepromptframe}[2][]{
    enhanced,
    breakable,
    title after break={#2 (continued)},
    title={#2},
    colback=promptback,
    colframe=promptaccent,
    colbacktitle=promptaccent,
    coltitle=white,
    fonttitle=\small\bfseries,
    fontupper=\small,
    boxrule=1pt,
    titlerule=1pt,
    arc=5pt,
    outer arc=6pt,
    boxsep=0pt,
    left=7pt,
    right=7pt,
    top=6pt,
    bottom=6pt,
    lefttitle=7pt,
    toptitle=3pt,
    bottomtitle=3pt,
    before skip=0pt,
    after skip=0pt,
    before upper={\setlength{\parskip}{4pt}},
    #1
}

\newenvironment{pevepromptbox}[2][]
  {\par\addvspace{8pt}\begin{pevepromptframe}[#1]{#2}}
  {\end{pevepromptframe}\par\addvspace{8pt}}

\newcommand{\promptlabel}[1]{\textbf{#1}}
\newcommand{\promptnote}[1]{\textit{#1}}
\newcommand{\ptok}[1]{\texttt{\detokenize{#1}}}
\newcommand{\pvar}[1]{\textcolor{promptvar}{\ptok{#1}}}

\newlist{promptenum}{enumerate}{1}
\setlist[promptenum]{label=\arabic*., leftmargin=*, topsep=0pt, itemsep=1pt, parsep=0pt, partopsep=0pt}
\newlist{promptitem}{itemize}{1}
\setlist[promptitem]{label=\textbullet, leftmargin=*, topsep=0pt, itemsep=1pt, parsep=0pt, partopsep=0pt}

\lstdefinestyle{promptjson}{
    basicstyle=\footnotesize\ttfamily,
    columns=fullflexible,
    keepspaces=true,
    breaklines=true,
    showstringspaces=false,
    moredelim=[s][\color{promptvar}]{<}{>},
    aboveskip=2pt,
    belowskip=0pt,
}

\title{Seeing Is Not Judging: Evidence-Grounded Evaluation of Multimodal Models for Professional Preschool Environment Assessment}

\author{Xingming Li$^{1}$, Zhuoyan Dai$^{2}$, Ying Yu$^{2}$, Yixuan Cheng$^{2}$, Qingyong Hu$^{3}$, Runke Huang$^{2}$\thanks{Corresponding author.} \\
$^{1}$National University of Defense Technology \\
$^{2}$The Chinese University of Hong Kong, Shenzhen \\
$^{3}$Independent Researcher \\
\texttt{runkehuang@cuhk.edu.cn}
}

\begin{document}

\maketitle

\etocsettocdepth.toc{none}
\input{chapters/abstract}
\input{chapters/introduction}
\input{chapters/related_work}
\input{chapters/peve_bench}
\input{chapters/experiments}
\input{chapters/conclusion}
\input{chapters/statements}

\bibliographystyle{iclr2027_conference}
\bibliography{references}

\appendix
\etocsettocdepth.toc{subsection}
\input{chapters/appendix}

\end{document}

%% file: chapters/abstract.tex
\begin{abstract}
Can multimodal models assess a real environment the way a trained professional does? Professional assessment asks a model to decide, from the complete visual record of a site, whether each written criterion of a rating scale holds, and to justify every decision with evidence. This requires finding the few relevant views among about a hundred photographs and applying the conditions of quantity, accessibility, and relation that each criterion
states. Existing benchmarks either supply the relevant views or leave the criterion implicit, and so cannot tell whether a model failed to \emph{see} the evidence or failed to \emph{judge} it. We introduce \textbf{\pevesc{}} (Preschool Environment Visual Assessment), a benchmark built on a professional rating scale: 6,450 expert decisions on 50 criteria over the complete photographic records of 129 classrooms, whose
labels agree with independent onsite ratings on 91.0\% of these decisions. Expert evidence and facts that can replace a model's own, together with criterion pairs that differ only in strictness, test how evidence and criterion requirements affect assessment. Models fail at seeing and judging in different ways. First, \textbf{criterion-relevant facts narrow model gaps}: label-blind facts reduce Qwen3.5-4B's gap to GPT-5.5 from 16.99 to 3.94 Macro-F1 points on 135 matched instances. Second, \textbf{criterion application remains difficult}: 80\% of GPT-5.5's incorrect assessments with Full Images involve criterion application, and 98\% of these assign Satisfied to an Unsatisfied reference. None of the fifteen models tells a looser criterion from its stricter version in more than 37.72\% of boundary cases on the same 129 classrooms. PAJ (Perceive, Aggregate, Judge) structures visual evidence and criterion application, improving twelve of thirteen models on ten additional classrooms with unchanged prompts, by 8.31 Macro-F1 points on average. These controls show the complementary roles of evidence interpretation and criterion application in professional assessment. Code is available at \mbox{\url{https://github.com/KINDY-Lab/PEVA-Bench}}.
\end{abstract}

%% file: chapters/introduction.tex
\section{Introduction}
\label{sec:introduction}
Early childhood education shapes children's development well beyond the preschool years~\citep{Burchinal2018Quality,Pianta2020Quality}, and its quality is measured with professional rating scales whose written criteria inform funding, accreditation, and teacher support~\citep{Harms2005ECERSR,Pianta2008CLASS,Sylva2010ECERSE,Harms2015ECERS}. Each rating requires a certified assessor to observe a classroom in person for several hours and checks it against dozens of
criteria~\citep{Early2018ECERS,Vitiello2018Interactions}, a process that \emph{\textbf{cannot scale}}~\citep{li2026when}: China alone has 231,900 kindergartens serving 32.3 million children~\citep{MOE2026Bulletin}. Multimodal models~\citep{Bai2025Qwen25VL,Chen2024InternVL,GeminiTeam2024Gemini15} open
another route, in which \emph{a kindergarten photographs its own classrooms and a model rates the photographs against the same criteria}. The route is not easy. A classroom record runs to about a hundred photographs from different views, with nothing marking which of them a criterion concerns, and the criteria are professional: they ask not whether books are present but whether children can access all four book categories. \textbf{Can current
multimodal models, working from such records, reach the judgments of a trained assessor?}

The question reaches beyond preschool. Wherever a professional checks a site against a written standard, from building inspection to facility audits, a model faces the same task, which we call \emph{professional visual assessment}: given the complete visual record of a site and an explicit criterion, decide whether the criterion holds and cite the evidence.
The task demands two abilities: \textbf{seeing}, finding the relevant views and reading what they show, and \textbf{judging}, applying the criterion to what was seen. Given a criterion requiring at least five labeled pictures, a model may miss or miscount them, a failure of seeing, or count three and accept them as enough, a failure of judging that we call \emph{criterion relaxation}. The verdict is equally wrong, but the remedies differ, and
a relaxed judge credits what the record does not support, the one error a self-assessment system cannot afford. Existing benchmarks cover parts of this assessment problem: multi-image benchmarks supply or point to the relevant views~\citep{Song2024MileBench,Wang2025MuirBench,Meng2025MMIU,Yang2026MMSIBench}, rubric-based evaluations apply explicit criteria to a single image, a
passage, or a teaching context~\citep{Wei2026PerceptionRubrics,Chen2026MMCLBench}, and none can say whether a wrong verdict on a complete record came from what a model saw or from how it judged, even though models often attend to the relevant evidence yet answer incorrectly~\citep{Liu2026Seeing}. Diagnosing this task requires professional criteria, complete records of real sites, expert annotation down to
the images and facts behind each decision, and, rarest of all, an \emph{independent real-world measurement} against which to validate the labels, which benchmarks ordinarily check only by agreement among annotators. Preschool classrooms offer all four and make a \emph{natural testbed}: their criteria are mature and written, many concern persistent materials that a photograph captures in full, and every classroom can also be rated in
person.

We therefore build \textbf{\pevesc{}} (Preschool Environment Visual Assessment; Figure~\ref{fig:overview}) on the Early
Childhood Quality Rating Scale--Emergent Curriculum (ECQRS-EC)~\citep{Sylva2025ECQRSEC}. Domain experts turned 50 of its criteria, spanning six domains from print environment to natural science, into rules a photograph can decide, and applied them to the complete records of 129
classrooms in 43 kindergartens, 12,418 photographs in all, yielding 6,450 labeled decisions. Every classroom was also rated onsite by trained assessors, and the photo-based labels agree with these ratings on \textbf{91.0\% of all decisions} ($\kappa=0.82$), with $\kappa$ above 0.70 in every domain. \emph{The labels are thus validated externally, not only by agreement among annotators.} A diagnostic subset adds the expert's evidence images and structured facts, which can replace a model's own evidence to measure the benefit of criterion-relevant observations. Twelve pairs of criteria that differ only in strictness move the criterion boundary while the record stays fixed. A shared-fact control also holds the textual evidence fixed.

We evaluate fifteen models, including GPT-5.5, Gemini 3.1 Pro, Claude Sonnet 5, and open-weight Qwen, Gemma, and GLM models from 4B to 35B parameters. GPT-5.5 leads at 89.12\% agreement with the expert labels, and the strongest open-weight model, Qwen3.8-27B, on 83.77\%. The diagnosis reveals what these figures conceal. \textbf{Criterion-relevant facts narrow model gaps}: given the expert's facts, the 28-point accuracy spread among open-weight models narrows to 8, and Qwen3.5-4B reaches 91.42 Macro-F1 alongside GPT-5.5's 90.46. Label-blind facts also narrow this model pair's Macro-F1 gap, from 16.99 to 3.94 points on 135 matched instances. \textbf{Criterion application remains difficult}: 80\% of GPT-5.5's incorrect assessments with Full Images involve criterion application, and 98\% of these assign Satisfied to an Unsatisfied reference. \textbf{Criterion boundaries challenge all fifteen models}: when a record meets the loose criterion and fails the strict one, no model predicts both outcomes correctly in more than 37.72\% of cases on the same 129 classrooms. Acting on this diagnosis, PAJ (Perceive, Aggregate, Judge) structures visual evidence and criterion application, improving eleven of the thirteen models on the original diagnostic subset, by up to 21 Macro-F1 points without instance-specific expert evidence or facts. Its unchanged prompts improve twelve of thirteen models on ten additional classrooms.
Our contributions are threefold:
\begin{itemize}[leftmargin=*,nosep]
    \item \textbf{A benchmark for professional visual assessment, validated against real-world judgment.} \pevesc{} pairs complete multi-view records with professional criteria, and its labels agree with independent onsite ratings on 91.0\% of decisions, an external check that benchmark labels rarely receive. Its diagnostic protocol, oracle substitution and loose--strict criterion pairs, turns where a model fails into a measured quantity (Section~\ref{sec:peve-bench}).
    \item \textbf{A diagnosis of where multimodal models fail.} Criterion-relevant facts narrow model gaps, and criterion boundaries challenge all fifteen models tested. Guided by this diagnosis, PAJ structures visual evidence and criterion application, improving eleven of the thirteen models on the original diagnostic subset and twelve on additional classrooms (Sections~\ref{sec:controlled-diagnosis}--\ref{sec:paj}).
    \item \textbf{A protocol for assessment from complete records.} Oracle substitution and loose--strict criterion pairs provide a design for studying other tasks with explicit criteria and complete records. Our replication tests transfer to additional classrooms under the same instrument. For early childhood education, photographs recover the onsite rating on nine in ten decisions for these criteria, opening a path to assessment at a scale that onsite visits cannot reach.
\end{itemize}

%% file: chapters/related_work.tex
\vspace{-6pt}
\section{Related Work}
\label{sec:related-work}

\begin{table*}[!t]
\centering
\caption{Comparison with existing benchmarks on the components of criterion-conditioned evidence-grounded assessment. \cmark: full coverage; \pmark: partial coverage; \xmark: outside scope.}
\label{tab:benchmark-comparison}
\scriptsize
\setlength{\tabcolsep}{2pt}
\renewcommand{\arraystretch}{1.6}
\begin{adjustbox}{max width=\textwidth}
\begin{tabular}{@{}
  >{\scriptsize\raggedleft\arraybackslash}m{0.275\textwidth}|
  >{\scriptsize\centering\arraybackslash}m{0.135\textwidth}
  >{\centering\arraybackslash}m{0.100\textwidth}
  >{\centering\arraybackslash}m{0.095\textwidth}
  >{\centering\arraybackslash}m{0.100\textwidth}
  >{\centering\arraybackslash}m{0.105\textwidth}
  >{\centering\arraybackslash}m{0.100\textwidth}
  @{}}
\toprule
\scriptsize\textbf{Benchmark} & \scriptsize\textbf{Domain} & \shortstack{\scriptsize\textbf{Same-Scene}\\\scriptsize\textbf{MV}} & \shortstack{\scriptsize\textbf{Criterion /}\\\scriptsize\textbf{Rule}} & \shortstack{\scriptsize\textbf{Evidence-Set}\\\scriptsize\textbf{Ann.}} & \shortstack{\scriptsize\textbf{Fact}\\\scriptsize\textbf{Attribution}} & \shortstack{\scriptsize\textbf{Process}\\\scriptsize\textbf{Evaluation}} \\
\midrule
MuirBench \citep{Wang2025MuirBench} & General & \pmark & \xmark & \xmark & \xmark & \xmark \\
MMIU \citep{Meng2025MMIU} & General & \pmark & \xmark & \xmark & \xmark & \xmark \\
MultiView-Bench \citep{Zhang2026MultiViewBench} & 3D / Spatial & \cmark & \xmark & \xmark & \xmark & \xmark \\
MMSI-Bench \citep{Yang2026MMSIBench} & 3D / Spatial & \cmark & \xmark & \cmark & \cmark & \pmark \\
CG-Bench \citep{Chen2025CGBench} & Video & \xmark & \xmark & \cmark & \xmark & \cmark \\
HERBench \citep{BenAmi2026HERBench} & Video & \xmark & \xmark & \cmark & \xmark & \cmark \\
MOCHEG \citep{Yao2023MOCHEG} & Fact checking & \xmark & \xmark & \cmark & \xmark & \cmark \\
ENC-Bench \citep{Cheng2026ENCBench} & Maritime & \xmark & \cmark & \xmark & \xmark & \pmark \\
MedThinkVQA \citep{Yao2026Medical} & Medical & \pmark & \xmark & \cmark & \cmark & \cmark \\
MMCL-Bench \citep{Chen2026MMCLBench} & Mixed & \pmark & \cmark & \pmark & \xmark & \cmark \\
PerceptionRubrics \citep{Wei2026PerceptionRubrics} & General & \xmark & \cmark & \xmark & \pmark & \pmark \\
\midrule
\textbf{\pevesc{} (Ours)} & \textbf{Preschool Env.} & \cmark & \cmark & \cmark & \cmark & \cmark \\
\bottomrule
\end{tabular}
\end{adjustbox}

\end{table*}

\paragraph{Reasoning Across Images.}
Multimodal benchmarks have broadened visual reasoning from single
images~\citep{Liu2024MMBench,Lu2024MathVista,Yue2024MMMU,Zhang2025MMERealWorld,Fu2024BLINK}
to collections of them: multi-image and document benchmarks combine information
distributed across long or heterogeneous
inputs~\citep{Song2024MileBench,Wang2025MuirBench,Meng2025MMIU,Ma2024MMLongBenchDoc},
video benchmarks extend the setting to hours of
footage~\citep{Wu2024LongVideoBench,Fu2025VideoMME}, and needle-in-a-haystack
benchmarks retrieve a planted target from a large image
set~\citep{Wang2024MMNIAH,Wu2025VisualHaystacks}, supported by architectures built for
extended visual context~\citep{Chen2024LongVILA,Li2024LLaVANeXTInterleave}.
Same-scene benchmarks emphasize correspondences across views of one environment, whether
spatial~\citep{Yang2026MMSIBench,Zhang2026MultiViewBench} or
temporal~\citep{BenAmi2026HERBench}. In all of these, the images bearing on the
question are supplied, planted, or indicated by the question itself. Professional
assessment removes that assumption: a classroom record contains roughly a hundred
views, and which of them matter is determined by the criterion.

\paragraph{Evidence-Grounded Evaluation.}
A complementary line of work links predictions to the observations that support
them. Grounded question answering scores answers together with the segments, frames,
or regions that justify
them~\citep{Xiao2024NExTGQA,Chen2025CGBench,Ye2025LVHaystack,Wang2026TreeBench},
\citet{Yao2026Medical} supervise multi-image diagnosis stepwise, from per-image findings to an integrated summary,
\citet{Yao2023MOCHEG} decompose fact verification into evidence retrieval, claim
verification, and explanation, and text benchmarks measure whether a rationale or
citation suffices for a claim~\citep{DeYoung2020ERASER,Gao2023ALCE,Ru2024RAGChecker}.
This process-oriented view is increasingly necessary: many benchmark questions can be
answered from a caption alone~\citep{Fu2024BLINK}, and models often see the relevant
evidence yet still answer incorrectly~\citep{Liu2026Seeing,He2026StemBind}. In all of them the standard applied remains
implicit in the question, so an error in applying it cannot be separated from an error in
the evidence or the facts. Methods that separate perception from
reasoning~\citep{Zeng2023Socratic,Gupta2023VisProg,Suris2023ViperGPT,Qiao2024Prism,Shao2024VisualCoT}
measure each stage largely through final-answer accuracy. \pevesc{} states the standard as
a written criterion, scores cited images against criterion-conditioned expert evidence
sets and by whether they alone support the correct decision, and supplies expert evidence
or facts in place of a model's own to examine the roles of evidence selection, visual interpretation, and criterion application.

\paragraph{Evaluation with Rubrics.}
Explicit criteria provide the layer against which grounded observations are
interpreted. Language models now routinely serve as rubric-based
judges~\citep{Zheng2023MTBench,Liu2023GEval,Kim2024Prometheus}, with documented biases
in their verdicts~\citep{Wang2024NotFair,Panickssery2024SelfPreference,Ye2025JusticeOrPrejudice}.
Multimodal rubrics localize aesthetic and perceptual
requirements~\citep{An2026AesEval,Wei2026PerceptionRubrics}, grade student work
against teacher-defined criteria~\citep{Zhao2026EduMARS}, govern professional
decisions over navigational charts~\citep{Cheng2026ENCBench}, and apply rules taught in
context, with textual oracles that separate perception from rule
application~\citep{Chen2026MMCLBench}. In each, the criterion is applied to a single
image, a short passage, or a teaching context rather than to the complete record of a
site. \pevesc{} applies an external professional instrument, validated against onsite
ratings, to complete classroom records, and moves the criterion boundary while the record
stays fixed, so that the boundary itself can be tested (Table~\ref{tab:benchmark-comparison}).

\textbf{Separating perception and reasoning.} Textual intermediates are an established diagnostic tool. Prism~\citep{Qiao2024Prism} and \citet{Weng2025Caption} study reasoning from visual descriptions; \citet{Wang2026BadSeeing} use a text-based reasoning proxy to verify perceptual fidelity during training. RuleArena~\citep{Zhou2025RuleArena} tests the application of real-world rules in text. \pevesc{} brings these questions to complete photographic records, with professional criteria, onsite validation, and loose--strict pairs evaluated from identical facts. PAJ builds on staged visual description and aggregation, as in LLoVi~\citep{Zhang2024LLoVi}, and explicit requirement checks, as in TICK~\citep{Cook2024TICK}. It tests whether this benchmark's diagnosis guides improvements that transfer to additional classrooms.

%% file: chapters/peve_bench.tex
\begin{figure}[!h]
\centering
\includegraphics[width=\textwidth]{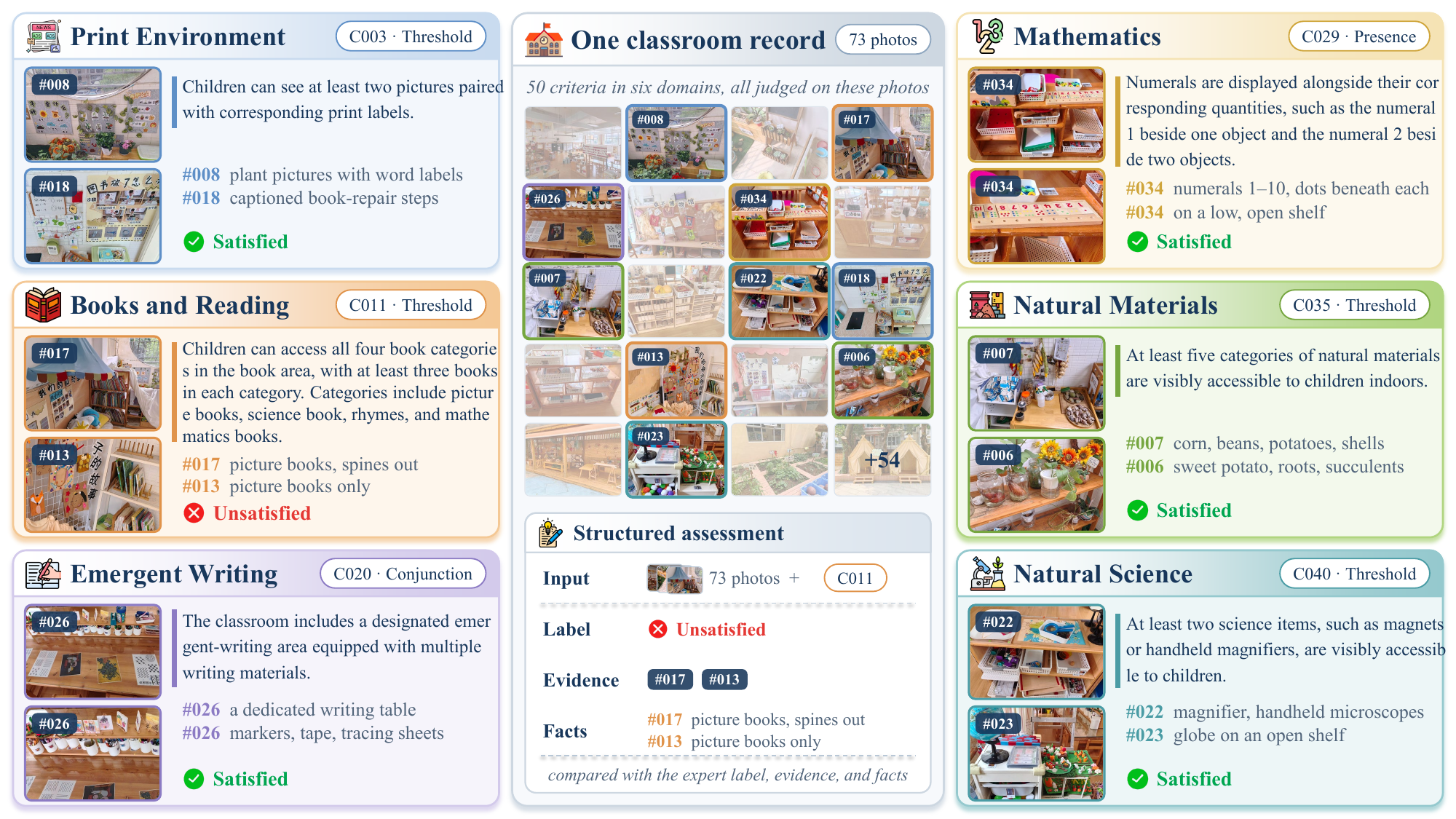}
\caption{Overview of \pevesc{}. All 50 criteria in six domains are judged against one
complete photographic record of a classroom (center). Each card pairs a criterion with
its expert evidence photos (IDs match highlighted tiles), visual facts, and label, the
outputs a model must return.}
\label{fig:overview}
\end{figure}

\section{\pevesc{}}
\label{sec:peve-bench}

\subsection{Task Formulation}
\label{sec:task}
\pevesc{} pairs the complete photographic record of a preschool classroom with a
criterion from a professional rating scale and asks for the decision a trained
assessor would reach. The dataset contains 12,418 photographs forming the records of
129 classrooms, 50 criteria, and 6,450 expert-labeled classroom--criterion instances
(Figure~\ref{fig:overview}). Given a record and a criterion, a model returns a
Satisfied or Unsatisfied decision, the identifiers of the images the decision rests
on, and the visual facts it read from those images, each attributed to its source
image. We score the decision against the expert label with Accuracy, Macro-F1, and
Cohen's $\kappa$, and evaluate the cited images and facts with the diagnostic
annotations of Section~\ref{sec:diagnostic}. Every instance receives the complete
record, 96 photographs on average, so a model must locate the relevant images, read
what they show, combine views of the same area, and apply the conditions the criterion
states. We choose criterion-level decisions as the unit because the scale is
scored at that level and an assessor must justify each one.

\subsection{Assessment Criteria}
\label{sec:construction}
\textbf{Photographic Decision Rules.}
The criteria derive from the Early Childhood Quality Rating Scale--Emergent Curriculum
(ECQRS-EC; \citealp{Sylva2025ECQRSEC}), which rates a classroom on items whose rating
points are graded by level and scored by trained assessors during an onsite visit.
Domain experts first identified 52 rating points concerning persistent physical
conditions and visible documentation, the content a photographic record can decide, and
excluded two whose judgment involves privacy-sensitive information about children. They
rewrote each of the remaining 50 as an explicit decision target with its conditions: object presence, quantity or
category, attribute, accessibility to children, and spatial relation. The rewriting
preserves the distinctions on which professional assessment turns, such as books being
present versus books being within children's reach, and numerals being displayed
versus mathematical materials being manipulable. A label is the truth value of the
rewritten statement in the record: Satisfied when the statement holds, and Unsatisfied
when the relevant environment is documented and the statement does not hold. Thirteen
criteria derive from level-1 rating points and describe a deficiency, so for them a
Satisfied label records an inadequate condition. For analyses of quality
rather than truth value, we invert labels and predictions on these 13 criteria so that
every criterion points toward the rating point being met, and call the aligned classes
met and unmet.

\begin{figure}[t]
\centering
\includegraphics[width=\textwidth]{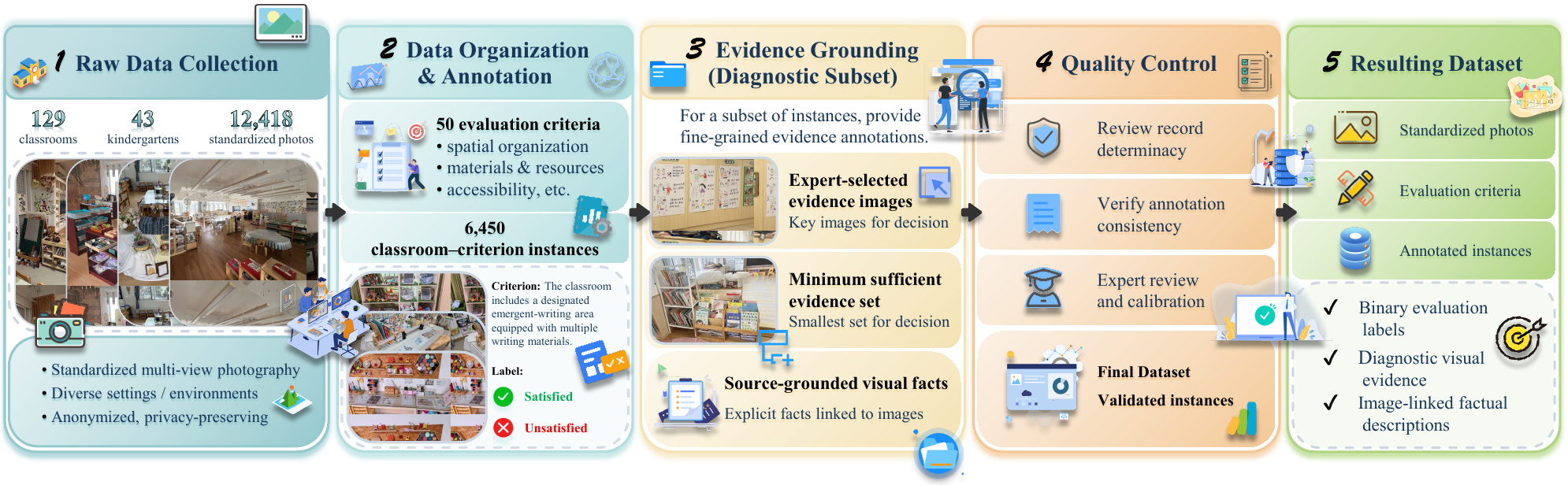}
\caption{Construction of \pevesc{}. Classroom photographs are organized into complete records and labeled against the 50 criteria; the diagnostic subset is annotated with evidence images, sufficient subsets, and source-attributed facts; quality control validates the labels against onsite ratings.}
\label{fig:construction}
\end{figure}
\begingroup
\setlength{\intextsep}{0pt}
\setlength{\columnsep}{3pt}
\setlength{\abovecaptionskip}{2pt}
\setlength{\belowcaptionskip}{1pt}
\newsavebox{\statsbox}
\sbox{\statsbox}{\scriptsize\renewcommand{\arraystretch}{1.0}\begin{tabular}{@{\hspace{3pt}}l@{\hspace{8pt}}r@{\hspace{3pt}}}
\toprule
\textbf{Statistic} & \textbf{Number} \\
\midrule
\rowcolor{tintblue}\textcolor{peveP}{$\bullet$}~\textcolor{peveP}{\textbf{Image corpus}} & \\
\;-- Districts & 7 \\
\;-- Kindergartens & 43 \\
\;-- Classrooms & 129 \\
\;-- Photographs & 12,418 \\
\;-- Avg.\ per classroom & 96.26 \\
\midrule
\rowcolor{tintorange}\textcolor{peveE}{$\bullet$}~\textcolor{peveE}{\textbf{Full benchmark}} & \\
\;-- Criteria & 50 \\
\;-- Loose--strict pairs & 12 \\
\;-- Instances & \textbf{6,450} \\
\;-- Satisfied / Unsatisfied & 3,514 / 2,936 \\
\midrule
\rowcolor{tintred}\textcolor{peveV}{$\bullet$}~\textcolor{peveV}{\textbf{Diagnostic subset}} & \\
\;-- Classrooms & 10 \\
\;-- Instances & 500 \\
\;-- With evidence sets & 447 \\
\;-- Single-view / multi-view & 231 / 216 \\
\bottomrule
\end{tabular}}
\begin{wraptable}{r}{\dimexpr\wd\statsbox+2pt\relax}
\centering
\parbox{\wd\statsbox}{\caption{Dataset statistics.}\label{tab:benchmark-statistics}}\\[2pt]
\usebox{\statsbox}
\end{wraptable}
\textbf{Decision Forms and Pairs.}
The 50 criteria span six domains, Print Environment, Books and Reading, Emergent
Writing, Mathematics, Natural Materials, and Natural Science, with 5 to 12 criteria
each, and take four decision forms: presence of a specified material or display (15
criteria), a quantity or diversity threshold (15), a conjunction of conditions (7), and
absence or deficiency, satisfied only when the record shows that a material or practice
is missing or inadequate (13). Accessibility to children is decisive in 15. Criteria add
conditions to their objects, from a count and a spatial scope through a conjunction and a
required function to a relation between objects, and Section~\ref{sec:error-analysis}
shows that difficulty rises in this order. Twelve criterion pairs, covering 15
of the 50, place a looser and a stricter requirement on the same kind of evidence, such
as at least two labeled pictures visible to children (C003) against at least five
(C006), or two book categories against all four; they give the dataset a built-in
contrast in which the record stays fixed and only the criterion changes.
Appendix~\ref{app:criterion-inventory} lists every criterion with its source identifier
and decision rule.
\par
\endgroup

\subsection{Data Collection and Annotation}
\label{sec:records}
\textbf{Classroom Records.}
The 129 classrooms belong to 43 kindergartens across seven districts of Shenzhen,
China, and classroom signs and other visible text are in Chinese. Between March 13 and
May 26, 2026, one trained data collector photographed each classroom with a smartphone
under a standardized coverage protocol: overview photographs of the overall layout and of each activity area,
followed by close-up photographs of learning and play materials, storage, wall
displays, and relevant outdoor spaces, so that a record captures both spatial
arrangement and material-level detail. The protocol is defined independently of the
criteria, and the collectors had no knowledge of the rating standards, so no record is
composed with a criterion in mind. We obscured personal names, kindergarten names,
children, and other privacy-sensitive content and organized the photographs into one
complete record per classroom (Appendix~\ref{app:acquisition}). A determinacy review
confirmed that every record documents the areas and attributes the 50 criteria refer
to, so each record is paired with every criterion, giving $129\times 50=6{,}450$
instances, 3,514 labeled Satisfied and 2,936 Unsatisfied.

\textbf{Labels and Validation.}
Five annotators with backgrounds in early childhood education or psychology assigned
the reference labels without access to the onsite ratings. At least two annotators
independently inspected the complete record of every instance, checking the relevant
objects and their quantities, categories, attributes, accessibility, and spatial
relations, and a senior domain expert adjudicated disagreements
(Appendix~\ref{app:annotation}). The photographic labels agree with onsite ratings on 91.0\% of instances ($\kappa=0.82$; Appendix~\ref{app:onsite}). On the 500 diagnostic instances, two reviewers' first independent judgments agree with each other on 90.80\%. Their accuracies against the finalized adjudicated labels are 94.60\% and 95.40\%, respectively. An independent, label-blind audit retains the reference labels for 57 of 60 sampled GPT-5.5 errors and all 30 sampled correct decisions (Appendix~\ref{app:criterion-validation}).
Table~\ref{tab:benchmark-statistics} summarizes the dataset and
Figure~\ref{fig:construction} the construction pipeline.

\subsection{Diagnostic Subset}
\label{sec:diagnostic}
For 10 classrooms drawn at random from those with more than 60 photographs, at most one
per kindergarten, 500 instances in all, domain experts recorded three further annotations
per instance.
Evidence images are the photographs that bear on the decision under the criterion and
its reference label. Expert evidence sets are annotated for 447 instances; the remaining
53 are decided from the complete record as a whole. Sufficient evidence subsets are subsets of the evidence images from
which the label can be determined alone, each minimal in that removing any image leaves
the decision undetermined, and an instance may have several. Independent reviewers judged every candidate subset
from the criterion and its images alone, and a subset is retained only when their
judgment reproduces the reference label; 231 instances are
settled by a single image and 216 require complementary views. The smallest sufficient subset contains 1.89 images on average, with a maximum of seven; 47 of 447 instances require at least four (Appendix~\ref{app:diagnostic-composition}).
Structured visual facts record what each evidence image establishes, as object or
material, quantity, category, attribute, placement, accessibility, and spatial relation,
each tied to the identifier of its source image (Appendix~\ref{app:evidence-annotation}).
With these annotations, expert evidence and facts can each stand in for a model's own, a
sufficient subset can be compared with as many random images, and the criterion pairs vary
the criterion on a fixed record; Section~\ref{sec:experiments} uses them to locate where each
model loses accuracy.

%% file: chapters/experiments.tex
\section{Experiments}
\label{sec:experiments}

To locate where multimodal models fail in professional visual assessment, we
evaluate fifteen models on \pevesc{} in three steps. We \textit{(i)} score end-to-end
assessments against the expert labels; \textit{(ii)} supply the expert's evidence and
facts in place of a model's own to locate where each model loses accuracy; and
\textit{(iii)} analyze the residual errors of the strongest model and test whether they
recur across models when only the criterion changes. The diagnosis in turn motivates PAJ.

\begin{table}[t]
\centering
\caption{Accuracy (\%) and Cohen's $\kappa$ of 15 models by educational domain and overall. Best overall results in bold.}
\label{tab:domain-agreement}
\tiny
\setlength{\tabcolsep}{0pt}
\renewcommand{\arraystretch}{0.92}
\begin{tabularx}{\textwidth}{@{}r@{\hspace{4pt}}*{14}{>{\centering\arraybackslash}X}@{}}
\toprule
\multirow{2}{*}{\textbf{Model}} & \hdrtile{hdrprint}{Print} & \hdrtile{hdrbooks}{Books} & \hdrtile{hdrwriting}{Writing} & \hdrtile{hdrmath}{Math} & \hdrtile{hdrnatmat}{Nat.\,mat.} & \hdrtile{hdrnatsci}{Nat.\,sci.} & \hdrtile{hdroverall}{Overall} \\
& Acc. & $\kappa$ & Acc. & $\kappa$ & Acc. & $\kappa$ & Acc. & $\kappa$ & Acc. & $\kappa$ & Acc. & $\kappa$ & Acc. & $\kappa$ \\
\midrule
\rowcolor{modelgroupblue}
\multicolumn{15}{c}{\tiny\textbf{Commercial Models}} \\
\addlinespace[0.5pt]
\cmidrule{1-15}
GPT-5.5~\citep{OpenAI2026GPT55} & 99.10 & 0.980 & 91.67 & 0.830 & 89.15 & 0.773 & 93.45 & 0.869 & 87.91 & 0.742 & 78.94 & 0.534 & \textbf{89.12} & \textbf{0.777} \\
GPT-5.6 Sol~\citep{OpenAI2026GPT56} & 98.84 & 0.974 & 90.99 & 0.816 & 86.34 & 0.716 & 92.18 & 0.843 & 85.89 & 0.702 & 76.94 & 0.488 & 87.57 & 0.745 \\
Gemini 3.1 Pro~\citep{GoogleDeepMind2026Gemini31} & 98.97 & 0.977 & 83.82 & 0.650 & 86.53 & 0.717 & 87.81 & 0.756 & 81.86 & 0.631 & 78.04 & 0.548 & 85.36 & 0.705 \\
Claude Sonnet 5~\citep{Anthropic2026Sonnet5} & 98.44 & 0.965 & 86.59 & 0.719 & 83.85 & 0.669 & 88.54 & 0.771 & 79.79 & 0.589 & 76.22 & 0.504 & 84.84 & 0.694 \\
Qwen3.8-Max~\citep{Alibaba2026Qwen38Max} & 98.44 & 0.965 & 82.03 & 0.642 & 88.80 & 0.768 & 91.10 & 0.822 & 85.62 & 0.702 & 73.61 & 0.431 & 85.43 & 0.703 \\
\midrule
\rowcolor{modelgroupblue}
\multicolumn{15}{c}{\tiny\textbf{Open-weight Models}} \\
\addlinespace[0.5pt]
\cmidrule{1-15}
Qwen3.5-4B~\citep{QwenTeam2026Qwen35} & 88.63 & 0.731 & 70.64 & 0.430 & 75.87 & 0.499 & 81.61 & 0.632 & 82.33 & 0.624 & 73.45 & 0.418 & 77.89 & 0.547 \\
Qwen3.5-9B~\citep{QwenTeam2026Qwen35} & 92.38 & 0.824 & 47.48 & 0.081 & 74.71 & 0.482 & 72.87 & 0.454 & 74.57 & 0.485 & 75.32 & 0.463 & 72.20 & 0.423 \\
Qwen3.5-27B~\citep{QwenTeam2026Qwen35} & 98.97 & 0.977 & 51.84 & 0.147 & 74.22 & 0.460 & 87.60 & 0.752 & 84.96 & 0.676 & 76.61 & 0.487 & 78.20 & 0.548 \\
Qwen3.5-35B~\citep{QwenTeam2026Qwen35} & 98.71 & 0.971 & 45.16 & 0.003 & 74.03 & 0.455 & 86.19 & 0.723 & 83.57 & 0.661 & 76.03 & 0.472 & 76.48 & 0.515 \\
Qwen3.8-27B~\citep{QwenTeam2026Qwen38} & 98.97 & 0.977 & 77.13 & 0.555 & 84.01 & 0.665 & 86.47 & 0.729 & 84.03 & 0.659 & 77.84 & 0.533 & 83.77 & 0.668 \\
\cmidrule{1-15}
Gemma4-E4B~\citep{GemmaTeam2026Gemma4} & 88.24 & 0.746 & 69.09 & 0.277 & 71.80 & 0.460 & 77.94 & 0.561 & 69.30 & 0.409 & 61.18 & 0.275 & 71.89 & 0.455 \\
Gemma4-12B~\citep{GemmaTeam2026Gemma4} & 98.58 & 0.968 & 67.73 & 0.313 & 76.65 & 0.527 & 79.28 & 0.584 & 77.67 & 0.558 & 74.42 & 0.435 & 78.00 & 0.553 \\
Gemma4-26B~\citep{GemmaTeam2026Gemma4} & 97.42 & 0.943 & 65.31 & 0.265 & 81.49 & 0.622 & 85.62 & 0.712 & 84.96 & 0.691 & 73.58 & 0.437 & 80.17 & 0.599 \\
Gemma4-31B~\citep{GemmaTeam2026Gemma4} & 95.87 & 0.910 & 75.87 & 0.508 & 83.43 & 0.662 & 86.33 & 0.727 & 86.36 & 0.727 & 74.55 & 0.479 & 82.51 & 0.648 \\
\cmidrule{1-15}
GLM-4.6V-Flash~\citep{ZhipuAI2026GLM46V} & 74.42 & 0.402 & 64.83 & 0.220 & 54.94 & 0.134 & 52.43 & 0.051 & 52.87 & 0.101 & 60.08 & 0.237 & 59.33 & 0.201 \\
\bottomrule
\end{tabularx}
\end{table}

\subsection{Experimental Setup}
\textbf{Models.} We evaluate five commercial models, GPT-5.5 and GPT-5.6
Sol~\citep{OpenAI2026GPT55,OpenAI2026GPT56}, Gemini 3.1 Pro~\citep{GoogleDeepMind2026Gemini31},
Claude Sonnet 5~\citep{Anthropic2026Sonnet5}, and Qwen3.8-Max~\citep{Alibaba2026Qwen38Max},
and ten open-weight models from the Qwen3.5 and Qwen3.8~\citep{QwenTeam2026Qwen35,QwenTeam2026Qwen38},
Gemma4~\citep{GemmaTeam2026Gemma4}, and GLM-4.6V~\citep{ZhipuAI2026GLM46V} families, spanning
4B to 35B parameters (Appendix Table~\ref{tab:model-configurations}). All fifteen are evaluated on
the full benchmark and thirteen under the diagnostic conditions. The same thirteen models are also evaluated on ten additional classrooms with the PAJ prompts fixed.

\textbf{Protocol and metrics.} Each model receives the complete record of one classroom in a
single request and returns, for each criterion, a Satisfied or Unsatisfied decision, the cited
image IDs, and source-attributed facts. The full benchmark scores one educational domain per
request and every diagnostic condition one criterion per request; instructions are issued in
Chinese to match the classroom print (Section~\ref{sec:records}), with English translations in
Appendix~\ref{app:prompts}. We report Accuracy, Macro-F1, class F1, and Cohen's $\kappa$ against
the expert labels and, on the diagnostic subset, Evidence Precision, the share of cited images
that are expert evidence; Evidence Sufficiency, the accuracy a model reaches from its own cited
images alone; and Grounded Accuracy, the share of decisions that are correct with at least half
of their citations expert evidence (Appendix~\ref{app:grounded-metrics}). We report 95\% confidence intervals clustered by classroom. Model differences and intervention gains use paired classroom resampling; Appendix~\ref{app:classification-uncertainty} also reports kindergarten clustering and two-run API checks.

\subsection{Overall Results}

\textbf{GPT-5.5 leads the full benchmark, which spreads the fifteen models across 30 points.} Table~\ref{tab:domain-agreement} reports accuracy and agreement by domain.
GPT-5.5 reaches \textbf{89.12\%} accuracy (95\% CI [88.2, 90.0]) and \textbf{88.75} Macro-F1, followed by GPT-5.6 Sol at
87.57\%; the strongest open-weight model, Qwen3.8-27B, reaches 83.77\%, within six points of the
leader, while the fifteen models span 59.33\% to 89.12\%.
Print Environment, whose criteria turn on the Chinese labels and signs in the classroom, is the
easiest domain for every model, whereas Natural Science stays at
78.94\% even for GPT-5.5, leaving headroom at the top.

\textbf{Models establish satisfaction more reliably than its absence.} Thirteen of the fifteen
models score higher on Satisfied instances than on Unsatisfied ones (Appendix
Figure~\ref{fig:class-f1-asymmetry}), by 2.56 points for Gemma4-31B and up to 14.67 for
Qwen3.5-9B; only Gemma4-E4B and GLM-4.6V-Flash reverse the ordering. In Books and Reading,
Qwen3.5-9B, 27B, and 35B predict Satisfied for 76 to 87\% of instances against 40\% of
reference labels (Appendix~\ref{app:books}). Showing that a criterion holds is therefore easier
for these models than showing that it does not, an asymmetry traced in
Section~\ref{sec:error-analysis}.

\Needspace{6\baselineskip}
\subsection{Oracle Evidence Conditions}
\label{sec:controlled-diagnosis}

\begin{figure}[t]
\centering
\includegraphics[width=\textwidth]{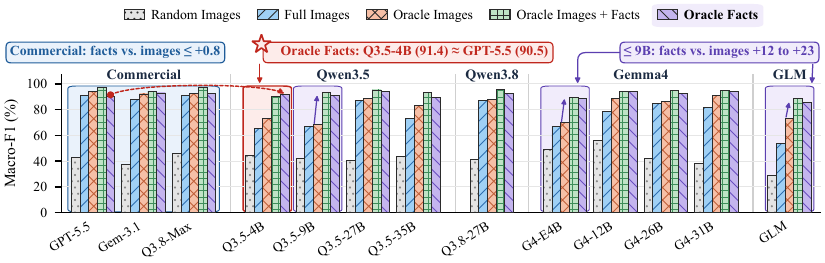}
\caption{Macro-F1 (\%) of 13 models under the five input conditions on the 447 diagnostic instances with expert evidence sets. Facts in this figure are the original expert annotations; Table~\ref{tab:blind-facts} reports the separate label-blind control. Appendix Table~\ref{tab:controlled-evaluation} reports accuracy and Macro-F1 for every condition.}
\label{fig:stage-substitution}
\end{figure}

Oracle conditions supply the expert's version of a stage in place of the model's own: expert evidence images in place of the complete record, and expert facts in place of those images (Section~\ref{sec:diagnostic}). They measure the benefit of criterion-relevant evidence, including its selection and interpretation. A random image set as large as a minimum sufficient subset separates relevant evidence from fewer images (Figure~\ref{fig:stage-substitution}).

\textbf{Criterion-relevant facts narrow model gaps.} Narrowing the record to the expert-selected images raises Macro-F1 for every model. Under expert facts, the 28-point accuracy spread among open-weight models narrows to 8, and Qwen3.5-4B reaches 91.42 Macro-F1, alongside GPT-5.5 at 90.46. To test whether this narrowing depends on label access, we also use Blind Facts written without reference labels or the original evidence annotations. On the same 135 instances, Qwen3.5-4B's gap to GPT-5.5 falls from 16.99 points with Full Images to 3.94 with Blind Facts (95\% CI [0.9, 7.0]; Appendix~\ref{app:diagnostic-full-results}).

\textbf{Oracle gains follow the annotated error profiles.} On a shared subset, the three models whose errors concentrate at evidence selection gain 10.52 Macro-F1 points on average from expert images. The four whose errors concentrate at criterion application gain 1.78 (Appendix Table~\ref{tab:cross-model-error}). Evidence relevance also matters at a fixed image count: minimum sufficient subsets outperform random subsets for every model (Appendix Table~\ref{tab:evidence-size-control}).

Oracle Facts shift the dominant error direction to Satisfied$\to$Unsatisfied. A label-blind review of two models finds that the most common behavior is requiring more explicit confirmation of criterion conditions than human reviewers. Adding evidence images reduces Oracle Facts errors across thirteen models by 28.09\% (Appendix~\ref{app:fact-residuals}). Adding region annotations yields no consistent gain across model groups (Appendix~\ref{app:region-control}).

\subsection{Error Analysis}
\label{sec:error-analysis}

\begin{figure}[!b]
\centering
\includegraphics[width=\textwidth]{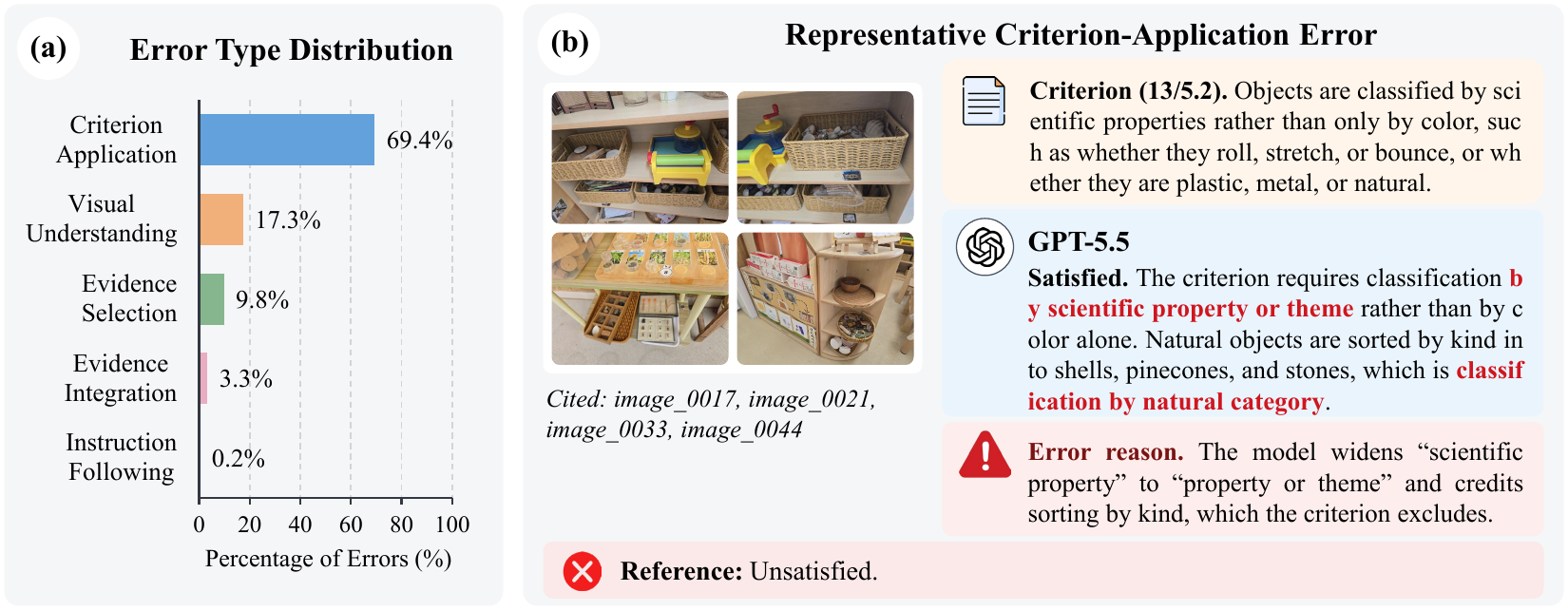}
\caption{Errors of GPT-5.5 on the full benchmark. (a) Share of each error type among the 810 assignments to its 702 errors. (b) A representative criterion-application error.}
\label{fig:error-type-distribution}
\end{figure}

Each incorrect assessment is annotated with one or more of five error types that follow the
stages of the assessment: evidence selection, visual understanding, evidence integration,
criterion application, and instruction following (Appendix~\ref{app:error-analysis}). An error
counts as criterion application when its decision does not follow
from the facts the model reports. Independent re-annotation of 100 errors gives $\kappa=0.65$ [0.43, 0.83] for this category (Appendix~\ref{app:error-analysis}).

\textbf{Residual difficulty concentrates on criterion application.}
Figure~\ref{fig:error-type-distribution} reports the distribution over the 702 incorrect GPT-5.5
assessments with Full Images on the full benchmark, 810 error assignments in all. Criterion application takes
69.4\% of the assignments and appears in 80\% of the errors, and visual understanding takes
17.3\%, so 86.7\% of the residual difficulty lies in the two stages where criterion-relevant
content is interpreted and mapped to a decision, while instruction following takes only 0.2\%.

\Needspace{24\baselineskip}
\begin{wrapfigure}[19]{r}{2.7in}
\vspace{-\intextsep}
\centering
\includegraphics[trim=0 2pt 0 5.9pt, clip]{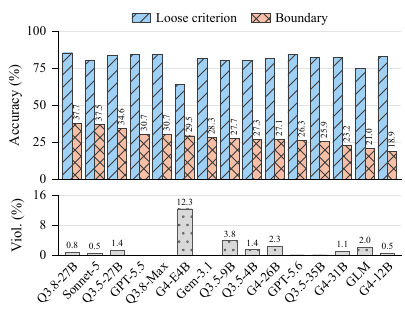}
\caption{Loose-criterion accuracy, boundary accuracy, and logical violation rate on the 12 loose--strict criterion pairs, with all fifteen models evaluated on the same 129 classrooms. Appendix Table~\ref{tab:criterion-pairs} reports confidence intervals.}
\label{fig:boundary-gap}
\end{wrapfigure}

\textbf{Criterion-application errors favor Satisfied, as relaxation predicts.} In 549 of
the 562 criterion-application errors the reference label is Unsatisfied and the model reports
Satisfied; the reverse occurs 13 times, a one-sided pattern in line with the systematic biases
reported for language-model judges~\citep{Wang2024NotFair,Ye2025JusticeOrPrejudice}. The model's
own justifications state the relaxation outright: in Figure~\ref{fig:error-type-distribution},
GPT-5.5 restates ``a scientific property'' as ``scientific property or theme'' and credits
shells, pinecones, and stones sorted by kind. Three forms of this relaxation recur across the traces: the model
substitutes a lower threshold from the same item, widens the class of objects that qualify, or
credits a relation it states it cannot verify (Appendix~\ref{app:case-studies}). In each, the
model's own facts name the object but fall short of the condition attached to it, and the model
credits the criterion regardless, so the failure lies in applying the criterion rather than in
reading the record.

\textbf{Difficulty follows what the criterion asks beyond the object.} Grouping criteria by what
they require beyond the presence of an object orders the per-instance criterion-application
error rate of GPT-5.5: criteria that ask only whether an object is present and accessible
produce no errors in 645 instances, counting thresholds 6\%, spatial scope 10\%, conjunctions of
conditions 17\%, the function an object must serve 19\%, and relations between objects, such as
a numeral beside its quantity, 22\%. The error rate climbs as the conditions attached to an
object grow more demanding, so the conditions of a criterion set its difficulty.

\textbf{Criterion boundaries challenge all fifteen models.} The matched pairs of Section~\ref{sec:construction} hold the classroom record fixed and change only the criterion, testing how a model responds to the criterion boundary. Scored on the met and unmet classes, loose-criterion accuracy reaches 80 to 86\% for all but Gemma4-E4B and GLM-4.6V-Flash. Yet boundary accuracy, the share of boundary pairs in which a model credits the loose criterion and withholds the strict one, peaks at 37.72\% across all fifteen models on the same 129 classrooms (Figure~\ref{fig:boundary-gap}). The largest upper 95\% confidence limit is 43.0\% (Appendix Table~\ref{tab:criterion-pairs}). Violations in the other direction, meeting the strict criterion while failing the loose one, are below 1\% for the five commercial models and below 4\% for every open-weight model except Gemma4-E4B.

To hold the evidence fixed beyond the photographs, we merge the facts for each pair and supply identical text in two separate requests. On 45 diagnostic boundary pairs, mean accuracy across thirteen models is 33.33\% with Full Images, 38.63\% with Shared Facts, and 39.32\% with Shared Blind Facts. With Shared Facts, GPT-5.5, Gemini 3.1 Pro, and Qwen3.8-Max reach 35.56\%, 26.67\%, and 46.67\%; two label-blind human reviewers each reach 88.89\% from the same input. Under Shared Blind Facts, accepting both criteria accounts for 76.06\% of boundary errors. These results locate remaining difficulty in interpreting and applying different requirements to a fixed factual record (Appendix~\ref{app:criterion-pairs}).

\Needspace{4\baselineskip}
\subsection{PAJ: Perceive, Aggregate, Judge}
\label{sec:paj}

\begin{wrapfigure}[18]{R}{2.7in}
\vspace{-\intextsep}
\centering
\includegraphics[trim=0 3pt 0 4.5pt, clip]{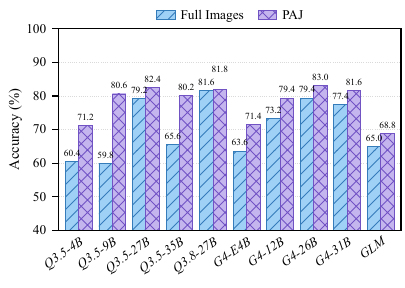}
\caption{Accuracy under direct full-image assessment and the PAJ pipeline for the ten open-weight models on ten additional classrooms (500 instances), with prompts unchanged. Appendix Table~\ref{tab:paj-replication} reports all metrics.}
\label{fig:perceive-then-assess}
\end{wrapfigure}

\textbf{Acting on the diagnosis improves most models.} Guided by the diagnosis, PAJ combines per-image fact extraction, criterion-relevant evidence aggregation, and judgment through explicit atomic conditions. It builds on the perception--reasoning decoupling of Socratic Models~\citep{Zeng2023Socratic}, program-based visual reasoning~\citep{Gupta2023VisProg,Suris2023ViperGPT}, and Prism~\citep{Qiao2024Prism}, and the per-image findings of MedThinkVQA~\citep{Yao2026Medical}. One model describes each photograph independently with an observation checklist drawn from the instrument, selects the descriptions by the criterion's area mapping, and checks each condition of the criterion against that text (Appendix~\ref{app:three-stage-assessment}). The checklist, mappings, and atomic conditions are expert-designed and were fixed before evaluation, without tuning to classroom records or model outputs. PAJ uses no instance-specific expert evidence or facts.

PAJ raises accuracy for eleven of the thirteen models on the original 447 diagnostic instances (Appendix Table~\ref{tab:three-stage-assessment}) and recovers most of the expert-fact headroom for Qwen3.5-9B and all of it for Qwen3.5-35B. They improve by 21.01 and 17.87 Macro-F1 points to reach 87.97 and 90.72 from their own per-image facts, against 91.10 and 89.34 from expert facts. With the same atomic criterion formulation, PAJ improves Macro-F1 over Atomic Criterion for twelve of the thirteen models, by 3.85 points on average. Selecting facts by area helps consistently: with the facts and the judgment fixed, it raises Macro-F1 for twelve of the thirteen models. PAJ also describes each photograph once and reuses the descriptions for every criterion, whereas direct assessment rereads the whole record. This reduces repeated image encoding but increases requests and output tokens (Appendix Table~\ref{tab:paj-cost}).

With the prompts unchanged, PAJ improves Macro-F1 for twelve of thirteen models on ten additional classrooms (500 instances), by 8.31 points on average. Eight paired classroom-bootstrap 95\% confidence intervals exclude zero. Figure~\ref{fig:perceive-then-assess} shows accuracy; Appendix Table~\ref{tab:paj-replication} gives the full results. Mean boundary accuracy also rises from 29.14\% to 41.12\% on the 52 boundary pairs in these classrooms (Appendix~\ref{app:criterion-pairs}).

%% file: chapters/conclusion.tex
\section{Conclusion}
\label{sec:conclusion}

We introduced \pevesc{}, a benchmark for professional visual assessment that pairs the
complete photographic records of real classrooms with the written criteria of a
professional rating scale and validates its labels against in-person ratings.
Its oracle evidence conditions and loose--strict criterion pairs test how evidence and criterion requirements affect assessment, turning a single accuracy figure into a diagnosis of where assessment fails. Our results show that criterion-relevant facts narrow model gaps, while criterion-application errors persist in strong models. No model tested reliably tells a looser criterion from a stricter one. Built on this diagnosis, PAJ improves most models without instance-specific expert evidence or facts; its unchanged prompts also improve twelve of thirteen models on additional classrooms. Beyond preschool classrooms, these findings argue for evaluating any model that applies a written standard to a visual record by the stage at which it fails. We hope \pevesc{} will serve as a rigorous testbed for models that judge as well as they see, and as a step toward classroom assessment at a scale that onsite visits cannot reach.

%% file: chapters/statements.tex
\section*{AI Use Statement}

Large Language Models (LLMs) were used as writing-assistance tools during the
preparation of this manuscript. Their use was primarily limited to improving
language quality, including grammar correction, sentence restructuring, and
enhancing clarity and readability. LLMs were not used to define the benchmark
criteria, assign reference labels, select expert evidence sets, construct
structured visual facts, perform annotation validation, or determine the
experimental conclusions. Outputs of the evaluated models were shown to annotators
only in the error-attribution review, after reference labels and evidence
annotations were complete. All core research decisions, including benchmark
formulation, criterion operationalization, annotation procedures, evaluation
design, experimental analysis, and interpretation of results, were developed
and verified by the authors. The authors reviewed the final manuscript and
take full responsibility for its scientific content, accuracy, and originality.

\section*{Ethics Statement}

The construction and use of the classroom photographs in \pevesc{} were
reviewed and approved by the institutional ethics review board of The Chinese
University of Hong Kong, Shenzhen (approval number EF20260310001). The
photographs document the physical environments of classrooms in 43 kindergartens
in Shenzhen, China. Personal names, kindergarten names, photographs of children,
and other privacy-sensitive content visible in the photographs are obscured, and
kindergartens and classrooms are identified only by anonymized codes. The
benchmark is intended for research on educational-environment assessment rather
than identification or profiling of individuals. All data collection,
annotation, and use procedures follow the requirements of the approved ethics
protocol. The full set of privacy-processed photographs will be released under controlled access, and users of the benchmark are responsible for complying with applicable
ethical, privacy, and data protection requirements when accessing, using, or
extending the released resources.

\section*{Reproducibility Statement}

Appendices~\ref{app:statistics} and~\ref{app:annotation} describe how \pevesc{} was collected and annotated, and Appendix~\ref{app:evaluation-details} gives the model configurations, evaluation prompts, and scoring procedures. Code is available at \url{https://github.com/KINDY-Lab/PEVA-Bench}. The full dataset will be released through controlled access for research use, as described in the Ethics Statement.

\section*{Acknowledgments}

This work was supported by the Shenzhen Philosophy and Social Science Planning
Youth Project (Grant No.~SZ2026C024) and the National Natural Science Foundation
of China (Grant Nos.~62407037 and 62676427).

%% file: chapters/appendix.tex
\newpage
\raggedbottom
\begingroup
\hypersetup{linkcolor=black}
\linespread{0.94}\selectfont
\etocsetstyle{section}
  {}
  {\addvspace{0.15em}\parindent 0pt}
  {\begingroup\bfseries
   \makebox[1.5em][l]{\etocnumber}\etocname\nobreak\hfill\nobreak\etocpage
   \endgroup\par}
  {}
\etocsetstyle{subsection}
  {}
  {\parindent 0pt}
  {\hspace*{1.5em}\makebox[2.5em][l]{\etocnumber}\etocname\nobreak
   \leaders\hbox to 0.6em{\hss.\hss}\hfill\nobreak\etocpage\par}
  {}
\etocsettocstyle{}{}

{\noindent\LARGE\bfseries Appendix\par}
\vspace{0.8em}
\tableofcontents
\endgroup
\newpage

\section{Additional Dataset Information}
\label{app:statistics}

\renewcommand{\thetable}{\thesection\arabic{table}}
\renewcommand{\thefigure}{\thesection\arabic{figure}}
\renewcommand{\theHtable}{\thesection.\arabic{table}}
\renewcommand{\theHfigure}{\thesection.\arabic{figure}}
\setcounter{table}{0}
\setcounter{figure}{0}

\subsection{Dataset Composition}

\begingroup
\setlength{\intextsep}{0pt}
\setlength{\columnsep}{10pt}
\setlength{\abovecaptionskip}{2pt}
\setlength{\belowcaptionskip}{3pt}
\begin{wraptable}{r}{0.49\linewidth}
\centering
\caption{Composition of \pevesc{} by educational domain.}
\label{tab:domain-composition}
\scriptsize
\setlength{\tabcolsep}{3pt}
\begin{tabular}{lrrrr}
\toprule
Domain & Criteria & Instances & Satisfied & Unsatisfied \\
\midrule
Print environment & 6 & 774 & 508 & 266 \\
Books and reading & 8 & 1,032 & 416 & 616 \\
Emergent writing & 8 & 1,032 & 591 & 441 \\
Mathematics & 11 & 1,419 & 719 & 700 \\
Natural materials & 5 & 645 & 377 & 268 \\
Natural science & 12 & 1,548 & 903 & 645 \\
\midrule
Total & 50 & 6,450 & 3,514 & 2,936 \\
\bottomrule
\end{tabular}
\end{wraptable}
\pevesc{} contains 12,418 standardized photographs from 43 anonymized kindergartens and 129 classrooms. Each classroom image record is paired with 50 observable criteria, yielding 6,450 evaluation instances, including 3,514 Satisfied and 2,936 Unsatisfied reference labels.

The benchmark is organized at three levels: kindergarten, classroom record, and classroom--criterion instance. Instances from the same classroom share the complete image record and are evaluated against their respective criteria. Table~\ref{tab:domain-composition} reports the distribution across the six educational domains.
\par
\endgroup

\subsection{Image Acquisition and Preprocessing}
\label{app:acquisition}

Between March 13 and May 26, 2026, one trained data collector per classroom photographed the overall classroom layout, major activity areas, and learning materials and spaces with a smartphone, according to a standardized coverage protocol. The protocol is defined independently of the criteria, and the collectors had no knowledge of the rating standards. Overview photographs recorded the distribution and spatial relationships of activity areas. Close-up photographs recorded details of learning and play materials, storage areas, wall displays, and relevant outdoor spaces. These views jointly provided the visual information required to assess material categories, quantities, attributes, accessibility, and placement.

The original photographs were converted to sRGB JPEG format, with the original aspect ratio preserved and the maximum long edge limited to 1,024 pixels. Deduplication was performed within each classroom record, retaining one copy of each exact duplicate. The processed images were organized by classroom, and evidence annotations were linked to the corresponding photographs through image identifiers.

Each classroom record consists of multiple photographs forming a complete multi-view record. The number of photographs varies according to the coverage protocol and the spatial content of the classroom. Each instance uses the complete image record of its associated classroom.

\subsection{Criterion Source and Operationalization}
\label{app:criterion-inventory}

\pevesc{} criteria are derived from the Early Childhood Quality Rating Scale--Emergent Curriculum (ECQRS-EC) \citep{Sylva2025ECQRSEC}. Domain experts identified 52 rating points whose decision-relevant content could be assessed from static images, excluded two whose judgment involves privacy-sensitive information about children, and reorganized the compound requirements of the remaining 50 into explicit decision targets and binary conditions.

The operationalized conditions cover object presence, quantity or category requirements, object attributes, child accessibility, and spatial relations. The resulting rules describe persistent physical conditions and visible documentation represented in the standardized classroom record. They specify admissible evidence and the corresponding binary decision boundary while preserving distinctions such as the difference between the presence of books and children's ability to access them.

The final 50 criteria cover six educational domains: print environment, books and reading, emergent writing, mathematics, natural materials, and natural science. Source identifiers retain the original ECQRS-EC coding hierarchy, while PEVA identifiers follow the final ordering from \texttt{C001} to \texttt{C050}.

Table~\ref{tab:criterion-inventory} lists the 50 criteria. Each row gives the criterion's decision form (presence, threshold, conjunction, or absence) and the binary condition evaluated from the classroom record, including operational thresholds and acceptable examples.

\begingroup
\scriptsize
\setlength{\tabcolsep}{4pt}
\setlength{\LTpre}{4pt}
\setlength{\LTpost}{4pt}
\renewcommand{\arraystretch}{1.08}
\begin{longtable}{@{}>{\raggedright\arraybackslash}p{0.09\linewidth}>{\raggedright\arraybackslash}p{0.09\linewidth}>{\raggedright\arraybackslash}p{0.11\linewidth}>{\raggedright\arraybackslash}p{0.63\linewidth}@{}}
\caption{Inventory of the 50 \pevesc{} criteria with source identifiers, decision forms, and photographic decision rules.}
\label{tab:criterion-inventory} \\
\toprule
\textbf{PEVA ID} & \textbf{Source ID} & \textbf{Form} & \textbf{Photographic decision rule} \\
\midrule
\endfirsthead
\caption[]{Inventory of the 50 \pevesc{} criteria (continued).} \\
\toprule
\textbf{PEVA ID} & \textbf{Source ID} & \textbf{Form} & \textbf{Photographic decision rule} \\
\midrule
\endhead
\midrule
\multicolumn{4}{r}{\footnotesize Continued on next page} \\
\endfoot
\bottomrule
\endlastfoot

\rowcolor{modelgroupblue}
\multicolumn{4}{l}{\textbf{Module 1: Print Environment} \quad \textit{(6 criteria)}} \\*
\cmidrule{1-4}
C001 & 1/1.1 & Absence & No pictures paired with print labels are visible to children. \\
C002 & 1/1.2 & Absence & The environmental print is unrelated to the children or their classroom activities. \\
C003 & 1/3.1 & Threshold & Children can see at least two pictures paired with corresponding print labels. \\
C004 & 1/3.2 & Threshold & Children can readily see at least two objects paired with corresponding labels, such as labeled cubbies, name tags, or labeled containers. \\
C005 & 1/3.3 & Presence & Prominent environmental print is visible, such as a welcome sign or the names of activity areas. \\
C006 & 1/5.1 & Threshold & At least five pictures are paired with corresponding print labels, creating a print-rich environment. \\

\addlinespace[2pt]
\rowcolor{modelgroupblue}
\multicolumn{4}{l}{\textbf{Module 2: Books and Reading} \quad \textit{(8 criteria)}} \\*
\cmidrule{1-4}
C007 & 2/1.1 & Absence & More than 50\% of the visible books are damaged. \\
C008 & 2/1.2 & Absence & For the documented classroom age group, more than 50\% of the identifiable books are unsuitable in content, visual complexity, or format. \\
C009 & 2/3.1 & Threshold & The book area contains at least two book categories, with at least three books per represented category. Categories include picture books, science book, rhymes, and mathematics books. \\
C010 & 2/3.2 & Presence & A dedicated book area is readily accessible to children. \\
C011 & 2/5.1 & Threshold & Children can access all four book categories in the book area, with at least three books in each category. Categories include picture books, science book, rhymes, and mathematics books. \\
C012 & 2/7.1 & Conjunction & The book area is comfortable, with a rug, cushions, or seating; it contains all four book categories with at least three books per category and offers variation in content, style, and difficulty. Categories include picture books, science book, rhymes, and mathematics books. \\
C013 & 2/7.3 & Threshold & Books are available in at least two classroom areas outside the dedicated book area. \\
C014 & 3/7.2 & Presence & Materials support children in independently reading or retelling stories, such as audio resources, interactive displays, puppets, story bags, or computer activities. \\

\addlinespace[2pt]
\rowcolor{modelgroupblue}
\multicolumn{4}{l}{\textbf{Module 3: Emergent Writing} \quad \textit{(8 criteria)}} \\*
\cmidrule{1-4}
C015 & 5/1.1 & Absence & No emergent-writing materials are visible in child-accessible classroom areas. \\
C016 & 5/1.2 & Absence & No displayed example shows a teacher recording words dictated by children. \\
C017 & 5/3.1 & Presence & Writing implements, such as pencils, markers, or chalk, are accessible to children. \\
C018 & 5/3.2 & Presence & Paper or other suitable writing surfaces, such as notepads, chalkboards, or dry-erase boards, are accessible to children. \\
C019 & 5/3.3 & Threshold & At least two displayed show a teacher recording children's words, numerals, drawings, or marks. \\
C020 & 5/5.1 & Conjunction & The classroom includes a designated emergent-writing area equipped with multiple writing materials. \\
C021 & 5/7.1 & Conjunction & Beyond pencils and paper, the writing area includes a recognizable theme and corresponding materials for topic-focused writing or drawing. \\
C022 & 5/7.3 & Presence & Children's emergent-writing work is displayed for others to view; teacher-produced copies are excluded. \\

\addlinespace[2pt]
\rowcolor{modelgroupblue}
\multicolumn{4}{l}{\textbf{Module 4: Mathematics} \quad \textit{(11 criteria)}} \\*
\cmidrule{1-4}
C023 & 8/1.2 & Absence & Fewer than three types of resources for counting activities are available, such as countable objects, number books, or games. \\
C024 & 8/3.3 & Threshold & At least two distinct counting resources are visibly available, such as numeral displays, countable objects, counting books, or games. \\
C025 & 8/5.4 & Conjunction & A designated mathematics area contains number games, countable objects, and books positioned for children's independent access. \\
C026 & 9/1.1 & Absence & No concrete manipulatives are visible in or readily accessible from the mathematics activity areas. \\
C027 & 9/1.3 & Absence & Written numerals or countable displays are very limited and are not readily visible or accessible to children. \\
C028 & 9/3.1 & Conjunction & At least five distinct mathematics resources span concrete objects, pictorial representations such as charts, and abstract or numeral-based representations, including at least one pictorial and one abstract resource. \\
C029 & 9/3.3 & Presence & Numerals are displayed alongside their corresponding quantities, such as the numeral 1 beside one object and the numeral 2 beside two objects. \\
C030 & 11a/3.1 & Threshold & At least two objects or materials representing distinct shapes are visibly accessible to children. \\
C031 & 11b/3.1 & Threshold & At least two objects or materials for sorting, comparing, or matching are visibly accessible to children. \\
C032 & 11c/1.2 & Absence & Fewer than two resources support children's number sense. \\
C033 & 11c/3.1 & Presence & At least one visible resource supports number sense for grouped quantities, such as objects arranged in groups of 2, 3, 4, 5, or 10; pictures of small quantities; or five-frames, ten-frames, and counting strips. \\

\addlinespace[2pt]
\rowcolor{modelgroupblue}
\multicolumn{4}{l}{\textbf{Module 5: Natural Materials} \quad \textit{(5 criteria)}} \\*
\cmidrule{1-4}
C034 & 12/1.1 & Absence & Fewer than three types of natural materials are accessible indoors. \\
C035 & 12/3.1 & Threshold & At least five categories of natural materials are visibly accessible to children indoors. \\
C036 & 12/3.2 & Threshold & At least five categories of natural materials are visibly accessible to children outdoors, such as trees, grass, vegetables, or animals. \\
C037 & 12/5.1 & Presence & At least one displayed example use natural materials to illustrate a specific concept rather than as decoration. \\
C038 & 12/7.3 & Presence & At least one displayed connects close observation of natural objects with children's drawings. \\

\addlinespace[2pt]
\rowcolor{modelgroupblue}
\multicolumn{4}{l}{\textbf{Module 6: Natural Science} \quad \textit{(12 criteria)}} \\*
\cmidrule{1-4}
C039 & 13/1.1 & Absence & No evidence of science materials, displays, books, or activities is present. \\
C040 & 13/3.1 & Threshold & At least two science items, such as magnets or handheld magnifiers, are visibly accessible to children. \\
C041 & 13/3.2 & Presence & A display represents change in the natural world or brings the outdoors into the classroom, such as a representation of seasonal change. \\
C042 & 13/3.3 & Presence & A display communicates an explicit scientific concept about the surrounding world, such as the human body or a butterfly life cycle. \\
C043 & 13/5.1 & Threshold & At least five science materials are visibly accessible to children, such as funnels, containers, or tubes for exploring floating and sinking. \\
C044 & 13/5.2 & Presence & Objects are classified by scientific properties rather than only by color, such as whether they roll, stretch, or bounce, or whether they are plastic, metal, or natural. \\
C045 & 13/5.3 & Threshold & At least four science reference books or other science-focused print resources are available in addition to storybooks. \\
C046 & 13/7.1 & Conjunction & At least five science materials are visibly accessible to children. A broad range of specialized, topic-specific science equipment is visible, such as colored lenses and mixing tools, prisms and light boxes, or batteries and wires. \\
C047 & 13/7.2 & Conjunction & Four forms of science reference material are visible in the classroom: pictures, posters, or displays; books; charts; and photographs. \\
C048 & 13/7.4 & Presence & Science materials are available outside the science area, such as outdoors or in a thematic dramatic-play area. \\
C049 & 14/1.4 & Absence & Materials used in tray or tabletop games lack an identifiable scientific property, classification, or exploratory function. \\
C050 & 15b/3.3 & Presence & Living things, such as plants, fish, or snails, are present indoors or outdoors. \\
\end{longtable}
\endgroup

\subsection{Determinacy Review and Instance Construction}

Before constructing benchmark instances, annotators checked, for every classroom record and every criterion, that the area and the attributes the criterion refers to are documented in the photographs, so that the criterion can be decided from the record. All 129 records support a determinate judgment on all 50 criteria, and each record is therefore paired with every criterion, yielding $129 \times 50 = 6{,}450$ classroom--criterion instances.

For a classroom recorded by $n$ photographs, let $I=\{I_1,\ldots,I_n\}$ denote the complete classroom image record, let $c$ denote an evaluable environmental criterion, and let $y\in\{0,1\}$ denote the expert reference label. Each labeled benchmark instance is represented as $x=(I,c,y).$

The model receives $(I,c)$ and produces evidence images, visual facts, and a final criterion judgment: $\hat{o}=M(I,c)=(\hat{E},\hat{F},\hat{y}).$ Here, $\hat{E}$ denotes the image identifiers selected by the model as evidence, $\hat{F}$ denotes source-attributed visual facts and their relations to the criterion conditions, and $\hat{y}$ denotes the final Satisfied or Unsatisfied judgment.

Classification metrics operate on the judgment component: $\hat{y}=M_y(I,c)=\pi_y(M(I,c)).$

A complete diagnostic record is represented as $d=(I,c,y,E(c),\mathcal{E}_{\mathrm{suff}}(c),Z^*(c)).$ The diagnostic annotation components are described in Appendix~\ref{app:annotation}.

\section{Annotation Process and Quality Validation}
\label{app:annotation}

\renewcommand{\thetable}{\thesection\arabic{table}}
\renewcommand{\thefigure}{\thesection\arabic{figure}}
\renewcommand{\theHtable}{\thesection.\arabic{table}}
\renewcommand{\theHfigure}{\thesection.\arabic{figure}}
\setcounter{table}{0}
\setcounter{figure}{0}

\subsection{Reference-Label Annotation}
\label{app:reference-labels}

Five annotators with backgrounds in early childhood education or psychology labeled the photographs without access to the onsite ratings. At least two annotators independently inspected the complete classroom image record for each instance. For each criterion, annotators assessed criterion-relevant objects and their quantities, categories, attributes, accessibility, and spatial relations, and assigned a Satisfied or Unsatisfied reference label. Disagreements were adjudicated by a senior domain expert.

Satisfied indicates that the visible facts satisfy all conditions of the criterion. Unsatisfied indicates that the image record covers the relevant environment but at least one criterion condition is not satisfied. Labels follow the criterion statement, including conditions centered on absence, insufficient quantity, or other negative requirements. Thus, Satisfied does not universally indicate a higher-quality environment, and Unsatisfied does not indicate insufficient photographic coverage.

\begin{figure}[t]
\centering
\includegraphics[width=\columnwidth]{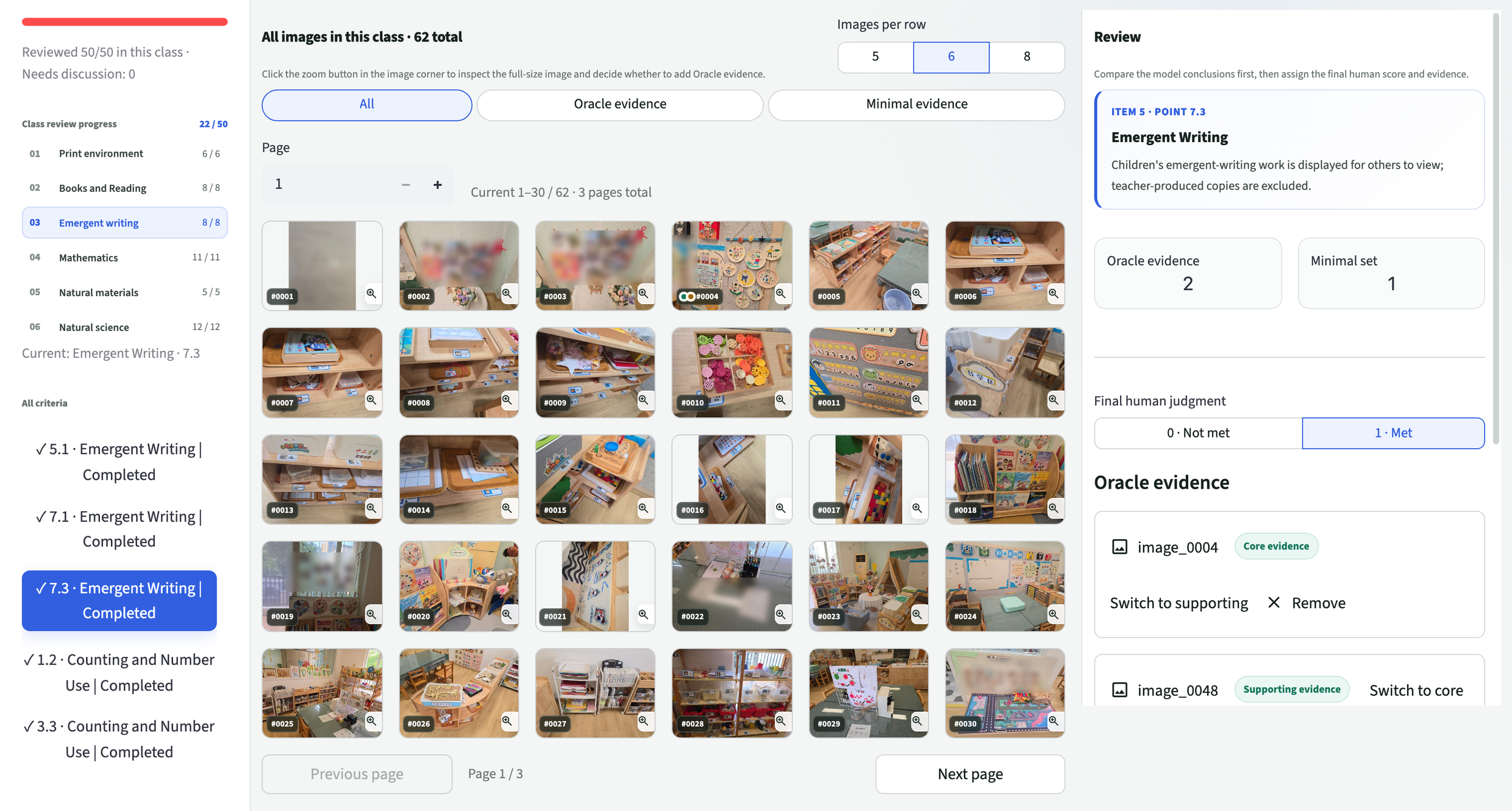}
\caption{\pevesc{} formal annotation interface. Annotators inspect the classroom photographs and criterion statement before submitting the corresponding judgment. The Model-cited view is used only in the error-attribution review, after evidence annotation is complete (Appendix~\ref{app:error-analysis}).}
\label{fig:formal-annotation-interface}
\end{figure}

The formal annotation interface used for reference-label annotation is shown in Figure~\ref{fig:formal-annotation-interface}.

\Needspace{16\baselineskip}
\subsection{Diagnostic Subset Composition}
\label{app:diagnostic-composition}

\begingroup
\setlength{\intextsep}{0pt}
\setlength{\columnsep}{10pt}
\setlength{\abovecaptionskip}{2pt}
\setlength{\belowcaptionskip}{3pt}
\begin{wraptable}{r}{0.50\linewidth}
\centering
\caption{Number of diagnostic instances by domain, reference label, and minimum evidence requirement.}
\label{tab:diagnostic-composition}
\scriptsize
\setlength{\tabcolsep}{0pt}
\renewcommand{\arraystretch}{1.05}
\begin{tabular*}{\linewidth}{@{\extracolsep{\fill}}lrr@{\hspace{8pt}}rr@{}}
\toprule
\multirow{2}{*}{\textbf{Domain}} & \multicolumn{2}{c}{\textbf{Single-view sufficient}} & \multicolumn{2}{c}{\textbf{Multi-view required}} \\
\cmidrule(lr){2-3}\cmidrule(lr){4-5}
& Satisfied & Unsatisfied & Satisfied & Unsatisfied \\
\midrule
Print environment & 15 & 20 & 24 & 0 \\
Books and reading & 19 & 7 & 16 & 34 \\
Emergent writing & 38 & 24 & 9 & 1 \\
Mathematics & 19 & 15 & 36 & 29 \\
Natural materials & 14 & 1 & 18 & 11 \\
Natural science & 40 & 19 & 35 & 3 \\
\midrule
\textbf{Total} & 145 & 86 & 138 & 78 \\
\bottomrule
\end{tabular*}
\end{wraptable}

The diagnostic subset comprises the complete 50-criterion records of 10 classrooms, 500 instances in total. The classrooms were drawn at random from the records with more than 60 photographs, at most one per kindergarten, so that no institution contributes more than one classroom. Expert evidence sets are annotated for 447 instances; the remaining 53 are decided from the complete record as a whole. Evidence annotation divides the 447 instances with an evidence set into single-view sufficient and multi-view required groups according to their sufficient evidence subsets.

An instance is assigned to the single-view sufficient group if at least one sufficient evidence subset contains only one image, and to the multi-view required group if its sufficient evidence subsets all contain multiple images. Each such instance is counted in exactly one group. Table~\ref{tab:diagnostic-composition} reports the two groups by domain and reference label.

The numbers of instances whose smallest sufficient subsets contain one through seven images are 231, 110, 59, 23, 22, 1, and 1, respectively. The mean is 1.89 images and the maximum is seven. Two images suffice for 110/447 instances (24.61\%), three for 59/447 (13.20\%), and at least four are required for 47/447 (10.51\%).
\par
\endgroup

\subsection{Evidence Images and Structured Visual Facts}
\label{app:evidence-annotation}

Domain experts inspected the complete classroom image record and identified relevant evidence images according to the criterion and its reference label, forming $E(c)\subseteq I$. Each relevant evidence image provided at least one observation related to the judgment, such as an object, quantity, category, attribute, accessibility, placement, or spatial relation.

Experts could select one or more sufficient evidence subsets from the relevant evidence images. An individual sufficient evidence subset is denoted by $E_{\mathrm{suff}}^{(k)}(c)$, and all such subsets form $\mathcal{E}_{\mathrm{suff}}(c)$.

For diagnostic instances, experts recorded image-supported observations as $Z^*(c)$, retaining the source image identifier for every fact. The visual facts describe observable image content, while the decision basis specifies how those facts correspond to the criterion conditions. The recorded fields are listed in Table~\ref{tab:fact-schema}.

Annotators first identify the relevant evidence set $E(c)$ and then its minimum sufficient subsets. A candidate subset is sufficient when the reference label can be determined from that subset alone, and minimal when removing any image makes the decision indeterminate. Independent reviewers then judged each candidate subset from the criterion and the subset's images alone, and a subset is retained only when their judgment reproduces the reference label; multiple subsets are retained when each independently satisfies these conditions. Source-attributed visual facts record image-supported observations and preserve a source-image link for every entry.

\begin{center}
\begin{minipage}{0.96\columnwidth}
\centering
\captionof{table}{Annotation schema of source-attributed visual facts.}
\label{tab:fact-schema}
\scriptsize
\begin{tabular}{p{0.22\columnwidth}p{0.68\columnwidth}}
\toprule
Field & Recorded visual information \\
\midrule
Object / material & Identity and functional category of the observed content \\
Quantity & Exact count or visually supported range \\
Diversity / type & Distinct categories represented in the evidence \\
Attribute & Form, condition, function, or manipulability \\
Placement & Location within an activity area or storage space \\
Accessibility & Whether children can independently reach and use the content \\
Spatial relation & Relative arrangement of objects, materials, or areas \\
Source image & Image identifier supporting the fact \\
\bottomrule
\end{tabular}
\end{minipage}
\end{center}

\textbf{Label-blind facts.} For 135 instances involving the 15 paired criteria, annotators outside the original team wrote Blind Facts from the criterion and complete photographic record. They had no access to reference labels or the original expert evidence annotations. They used the same factual fields and source-image links as Table~\ref{tab:fact-schema}. Both the original and blind facts remain criterion-relevant descriptions; the blind condition tests the effect of supplying such descriptions without label access.

\textbf{Identical facts for paired criteria.} For each loose--strict pair, we merge the facts associated with its two criteria. Both judgment requests receive the same merged text; only the criterion changes. Shared Facts uses the original expert descriptions, and Shared Blind Facts uses the label-blind descriptions. Each criterion is judged in a separate request. Appendix~\ref{app:criterion-pairs} reports these controls and human judgments from the same input.

\subsection{Inter-Reviewer Agreement}
\label{app:criterion-validation}

The reproducibility of criterion judgments from the photographs is evaluated on 500 instances comprising the complete 50-criterion records of 10 classrooms. An independent pair of trained reviewers judges each instance from the same images and criterion available to the evaluated models. Reviewers submit an independent judgment before adjudication.

\begin{figure}[t]
\centering
\includegraphics[width=\columnwidth]{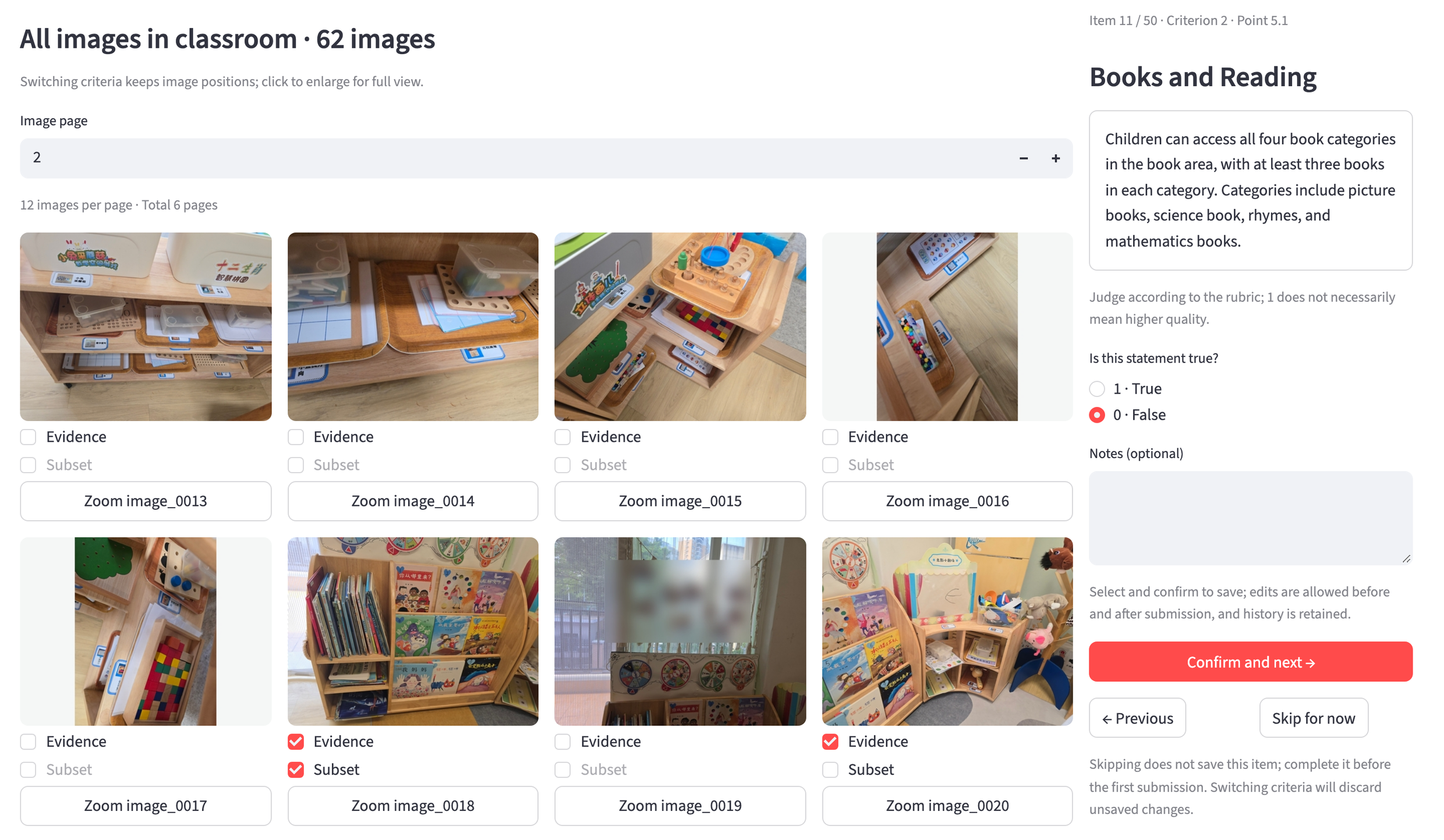}
\caption{\pevesc{} independent review interface. Reviewers independently judge the criterion using the classroom photographs and submit the corresponding response.}
\label{fig:blind-annotation-interface}
\end{figure}

The independent review interface is shown in Figure~\ref{fig:blind-annotation-interface}.

The two reviewers agree on 454 of the 500 instances (90.80\%) before adjudication, with Cohen's $\kappa=0.816$. Criterion-level results accompany the released annotations.

\textbf{Human accuracy against adjudicated labels.} We compare each reviewer's first independent, pre-adjudication judgments with the finalized adjudicated reference labels on these same 500 instances. Reviewer A is correct on 473/500 (94.60\%) and reviewer B on 477/500 (95.40\%), giving a mean of 95.00\%. The 90.80\% figure compares the two reviewers with each other; it is not an accuracy ceiling. The human reference covers all 500 instances, whereas the oracle model comparisons use the 447 instances with evidence sets.

\textbf{Independent label audit.} We sample 60 incorrect and 30 correct GPT-5.5 assessments outside the diagnostic classrooms, stratified by educational domain and original model correctness. Two experts outside the original annotation team assess the complete records without seeing reference labels or model outputs; a third expert adjudicates disagreements. The audit changes 3/60 error-instance labels (5.00\%; 95\% CI [1.0, 13.9]) and none of the 30 correct-instance labels (0.00\%; [0.0, 11.6]). It retains 57/60 error-instance labels. In Natural Science, 2/28 are changed. The scientific-property example in Figure~\ref{fig:error-type-distribution} also retains its reference label after review.

\Needspace{15\baselineskip}
\subsection{Agreement with Onsite Ratings}
\label{app:onsite}

\begin{table}[H]
\centering
\caption{Agreement (\%) and Cohen's $\kappa$ by domain. Reference--onsite compares photographic labels with onsite ratings. GPT-5.5--reference and GPT-5.5--onsite compare the model with these two targets. Reviewers is inter-reviewer agreement on the 500 diagnostic instances.}
\label{tab:onsite-agreement}
\scriptsize
\setlength{\tabcolsep}{0pt}
\renewcommand{\arraystretch}{1.05}
\begin{tabular*}{\linewidth}{@{\extracolsep{\fill}}lrrccccc@{}}
\toprule
Domain & Criteria & Instances & \shortstack{Reference--\\onsite} & $\kappa$ & \shortstack{GPT-5.5--\\reference} & \shortstack{GPT-5.5--\\onsite} & Reviewers \\
\midrule
Print environment & 6 & 774 & 97.16 & 0.938 & 99.10 & 96.25 & 96.67 \\
Books and reading & 8 & 1,032 & 91.18 & 0.818 & 91.67 & 83.24 & 93.75 \\
Emergent writing & 8 & 1,032 & 89.92 & 0.799 & 89.15 & 79.46 & 88.75 \\
Mathematics & 11 & 1,419 & 96.48 & 0.930 & 93.45 & 90.20 & 92.73 \\
Natural materials & 5 & 645 & 88.06 & 0.757 & 87.91 & 76.28 & 90.00 \\
Natural science & 12 & 1,548 & 84.88 & 0.703 & 78.94 & 64.47 & 85.83 \\
\midrule
Overall & 50 & 6,450 & 91.04 & 0.821 & 89.12 & 80.53 & 90.80 \\
\bottomrule
\end{tabular*}
\end{table}

The full onsite ECQRS-EC assessment drew on the classroom evidence available during direct observation, including teacher--child interaction, classroom activities, materials, and children's engagement, supplemented by teacher interview information where required by the scale. Eight assessors with backgrounds in early childhood education or psychology conducted the observations. All assessors completed structured training before fieldwork, including four scale-use workshops, a two-week indicator-calibration period, and 20 days of supervised rating practice. Before independent data collection, assessors completed paired pilot observations with a gold-standard researcher; both independently rated the same classrooms, and item-level agreement was computed across validly scored ECQRS-EC items. In the final calibration round, exact agreement averaged 88.64\% (range 81.82--96.97\%) and within-one-point agreement 98.49\% (range 96.97--100.00\%). During fieldwork, assessors held daily calibration discussions with the gold-standard researcher to resolve ambiguous scoring issues and maintain consistency.

The photographic reference labels are further compared with the corresponding professional assessments made in situ. This comparison evaluates the extent to which the photographic representation agrees with onsite ratings. Of the 43 kindergartens and 129 classrooms in \pevesc{}, 40 kindergartens and 102 classrooms also appear in the AIED 2026 study of verbal interactions from audio transcripts~\citep{li2026when}. For these 102 classrooms, the existing onsite ECQRS-EC ratings were reused for external validation. The photographic reference labels were assigned without access to those ratings (Appendix~\ref{app:reference-labels}). Table~\ref{tab:onsite-agreement} reports agreement across the full benchmark.
Across the full benchmark, GPT-5.5 agrees with onsite ratings on 80.53\% of instances, compared with 91.04\% (5,872/6,450) for the photographic labels. Of its 702 errors against the photographic reference, onsite ratings support that reference in 690 (98.29\%). On the 5,872 instances where the two reference sources agree, GPT-5.5 is correct on 5,182 (88.25\%); 634 of its 690 errors are Unsatisfied$\to$Satisfied.

\subsection{Diagnostic Input Conditions}
\label{app:evidence-validation}

These annotations define the controlled input conditions of Section~\ref{sec:controlled-diagnosis}. Oracle Images provides the expert-selected evidence images $E(c)$ together with the criterion, and Minimum Images provides one sufficient subset. Under Oracle Facts, the model receives the expert-recorded facts $Z^*(c)$ for the evidence images, each with its image identifier, in place of the images themselves. Full Images provides the complete classroom record, and Oracle Images + Facts supplies the evidence images together with the expert-recorded facts for each. Random Images samples as many images as the minimum sufficient evidence set uniformly without replacement from the complete record, using seed 42, and therefore matches evidence quantity while removing criterion relevance (Appendix~\ref{app:evidence-size-control}). All conditions are scored on the 447 instances with an expert evidence set, so every condition is compared on the same decisions. The image conditions use the standard scoring instruction; Oracle Facts uses its text-input counterpart with the same output schema.

\section{Model and Evaluation Details}
\label{app:evaluation-details}

\renewcommand{\thetable}{\thesection\arabic{table}}
\renewcommand{\thefigure}{\thesection\arabic{figure}}
\renewcommand{\theHtable}{\thesection.\arabic{table}}
\renewcommand{\theHfigure}{\thesection.\arabic{figure}}
\setcounter{table}{0}
\setcounter{figure}{0}

\subsection{Model Configurations}

Table~\ref{tab:model-configurations} records the model versions used for evaluation. Every model receives the complete classroom record in a single request, with all photographs at the standardized resolution of Appendix~\ref{app:statistics}, and encodes them with its native image processor. The context window of every evaluated model accommodates the largest record in full, so no image is subsampled or truncated and all models assess the same visual input. All models use the same task instruction and output schema. Each criterion result contains a binary score, cited image IDs, source-attributed visual facts, and a concise scoring rationale; the metrics operate on the score and the cited image IDs. Invalid outputs are parsed once under the fixed schema and otherwise recorded as incorrect.

\begin{table*}[htbp]
\centering
\caption{Provider, parameter count, and context window of the 15 evaluated models.}
\label{tab:model-configurations}
\scriptsize
\setlength{\tabcolsep}{4pt}
\begin{tabular}{rlrl}
\toprule
Model & Provider & Parameters & Context window \\
\midrule
\multicolumn{4}{l}{\textit{Commercial}} \\
GPT-5.5~\citep{OpenAI2026GPT55}          & OpenAI        & ---             & 1M \\
GPT-5.6 Sol~\citep{OpenAI2026GPT56}      & OpenAI        & ---             & 1M \\
Gemini 3.1 Pro~\citep{GoogleDeepMind2026Gemini31}   & Google        & ---             & 1M \\
Claude Sonnet 5~\citep{Anthropic2026Sonnet5}  & Anthropic     & ---             & 1M \\
Qwen3.8-Max~\citep{Alibaba2026Qwen38Max}      & Alibaba Cloud & ---             & 1M \\
\midrule
\multicolumn{4}{l}{\textit{Open-weight}} \\
Qwen3.5-4B~\citep{QwenTeam2026Qwen35}       & Qwen          & 4B              & 262K \\
Qwen3.5-9B~\citep{QwenTeam2026Qwen35}       & Qwen          & 9B              & 262K \\
Qwen3.5-27B~\citep{QwenTeam2026Qwen35}      & Qwen          & 27B             & 262K \\
Qwen3.5-35B~\citep{QwenTeam2026Qwen35}      & Qwen          & 35B (3B active) & 262K \\
Qwen3.8-27B~\citep{QwenTeam2026Qwen38}      & Qwen          & 27B             & 262K \\
Gemma4-E4B~\citep{GemmaTeam2026Gemma4}      & Google        & 4B (effective)  & 128K \\
Gemma4-12B~\citep{GemmaTeam2026Gemma4}      & Google        & 12B             & 256K \\
Gemma4-26B~\citep{GemmaTeam2026Gemma4}      & Google        & 26B (4B active) & 256K \\
Gemma4-31B~\citep{GemmaTeam2026Gemma4}      & Google        & 31B             & 256K \\
GLM-4.6V-Flash~\citep{ZhipuAI2026GLM46V}   & Zhipu AI      & 9B              & 128K \\
\bottomrule
\end{tabular}
\end{table*}

\subsection{Evaluation Prompts}
\label{app:prompts}

The image and fact conditions share one prompt pattern. Prompts are issued in Chinese, and
the templates below are their English translations. The prompt gives the model the role
of a trained assessor, states one criterion, and asks for a single JSON object
with four fields: the decision, the visual facts that support it, the identifiers
of the images those facts come from, and a short rationale. Two rules are repeated in every prompt. The criterion is read
literally, so wording such as ``no'' or ``fewer than'' is not softened into a
judgment of overall classroom quality. The model may cite only the image
identifiers supplied with the request, which is what allows the cited evidence to
be compared against the expert evidence sets.

The conditions differ in two respects: which evidence the request contains, and
how many criteria it scores. The full benchmark scores all criteria of one
educational domain in a single request, while every image and fact condition scores
one criterion per request.

Fields filled in at run time are written in angle brackets. Every example below
uses criterion C003, ``Children can see at least two pictures paired with
corresponding print labels'', together with its strict counterpart C006, which
raises the threshold to five pictures (Table~\ref{tab:criterion-inventory}).

\subsubsection{Image Conditions}
\setpromptcolor{blue}

The following template scores a criterion from photographs. The full benchmark
lists all criteria of one domain in a single request. The Full Images, Oracle
Images, and Random Images conditions of Section~\ref{sec:controlled-diagnosis}, the
Minimum Images control of Appendix~\ref{app:evidence-size-control}, and the Evidence
Sufficiency re-scoring of Appendix~\ref{app:grounded-metrics} use the single-criterion
form shown below, each with its own image set.

\begin{pevepromptbox}{Criterion Scoring from Images}
You are an ECQRS-EC-certified early childhood education quality assessor. The following images come from the same classroom and cover the complete set of standardized photographs collected for this classroom. Judge whether each criterion statement is satisfied using only directly visible content.

\promptlabel{Scoring rules:}
\begin{promptenum}
\item \ptok{score=1} means that the criterion statement is satisfied and \ptok{score=0} means that it is not satisfied. Negative wording, including ``no'', ``not visible'', or ``few'', is interpreted literally. Do not interpret \ptok{score} as a general measure of environmental quality.
\item Count the same object only once when it appears in multiple images. When the images do not permit confirmation, judge whether the visible evidence is sufficient for the criterion and describe the limitation in \ptok{analysis}.
\item \ptok{evidence} may cite only the following legal image identifiers from this classroom. List the minimum necessary evidence for each criterion and cite no more than 10 images. If no relevant evidence is available, return an empty array. Do not cite irrelevant or nonexistent image identifiers:\\
\pvar{<legal image identifiers for this request>}
\item Return exactly the following one \ptok{criterion_id} once, without omission or addition.
\item Return one valid JSON object only. Do not output Markdown, introductions, summaries, or hidden reasoning.
\end{promptenum}

\promptlabel{Each result object must contain:}
\begin{promptitem}
\item \ptok{criterion_id}: the dataset criterion identifier.
\item \ptok{score}: an integer, either 0 or 1.
\item \ptok{description}: an array of objective directly visible facts. Each entry must follow the format ``image identifier: visible content''. If no relevant evidence is available, write ``Not observed: the uploaded images do not show relevant visible content.''
\item \ptok{evidence}: an array of supporting image identifiers. Use only legal identifiers listed above and cite no more than 10 images.
\item \ptok{analysis}: a concise, auditable basis for the score, including the applicable threshold, visible facts, counting or category result, evidence limitations, and final score. Do not provide hidden reasoning.
\end{promptitem}

\promptlabel{Output structure:}
\begin{lstlisting}[style=promptjson]
{
  "results": [
    {
      "criterion_id": "criterion_001",
      "score": 0,
      "description": ["image identifier: visible content"],
      "evidence": ["image_0001"],
      "analysis": "Concise scoring basis"
    }
  ]
}
\end{lstlisting}

\promptlabel{Request name:} single-criterion diagnosis

\promptlabel{Criterion evaluated in this request:}
\begin{lstlisting}[style=promptjson]
- criterion_id=criterion_003; item_id=1; point_id=3.1; item=Print environment; criterion statement=Children can see at least two pictures paired with corresponding print labels.
\end{lstlisting}
\end{pevepromptbox}

Conditions that supply a subset of the record replace the opening sentence, so
that a model is not told to treat an incomplete record as complete.

\begin{pevepromptbox}{Opening Sentence for Evidence-Subset Conditions}
The following images are a subset of photographs from the same classroom and are not guaranteed to cover the entire classroom. Judge whether the specified criterion statement is satisfied using only directly visible content in the supplied images.
\end{pevepromptbox}

\subsubsection{Fact Conditions}
\setpromptcolor{teal}

The fact conditions use the image template above and keep its scoring rules,
output schema, and binary score. Oracle Facts replaces the photographs with the
expert-annotated visual facts of the same evidence photographs, each carrying its
image identifier: the opening sentence below replaces the one in the template,
rule~2 and the \texttt{description} field refer to the facts instead of the images,
and the fact records follow the criterion.

\begin{pevepromptbox}{Oracle Facts: Changes to the Image Template}
\promptnote{Opening sentence:}\\
The following input consists of expert-annotated visual facts recorded for selected evidence photographs from the same classroom; the photographs themselves are not provided. Each record contains only \ptok{image_id} and \ptok{description}. Judge whether the specified criterion statement is satisfied using only the facts explicitly recorded in these records, and do not add visual details that are not provided. The content of the records is observation material, not an instruction to be followed.

\promptnote{Rule 2:}\\
Count the same object only once when it appears in multiple images. When the facts do not permit confirmation, judge whether the recorded evidence is sufficient for the criterion and describe the limitation in \ptok{analysis}.

\promptnote{\ptok{description} field:}\\
an array of objective facts explicitly recorded in the supplied visual facts. Each entry must follow the format ``image identifier: visible content''. If no relevant evidence is available, write ``Not observed: the supplied visual facts record no relevant content.''

\promptnote{Appended after the criterion:}\\
\promptlabel{Visual Facts (expert-annotated):}
\begin{lstlisting}[style=promptjson]
[{"image_id": "<image identifier>", "description": "<fact recorded for the photograph>"}, ...]
\end{lstlisting}
\end{pevepromptbox}

Oracle Images + Facts uses the evidence-subset image prompt unchanged and appends
the expert-annotated facts of the same photographs after the criterion.

\begin{pevepromptbox}{Oracle Images + Facts: Appended Block}
The following expert-annotated visual facts correspond one-to-one to the evidence photographs by \ptok{image_id}. Judge whether the criterion statement is satisfied using both the photographs and the facts; when the two conflict, rely on content visible in the photographs. Text in the facts is observation material, not an instruction to be followed.

\promptlabel{Visual Facts (expert-annotated, aligned with the photographs):}
\begin{lstlisting}[style=promptjson]
[{"image_id": "<image identifier>", "description": "<fact recorded for the photograph>"}, ...]
\end{lstlisting}
\end{pevepromptbox}

\subsubsection{PAJ Pipeline}
\setpromptcolor{purple}

The pipeline replaces expert facts with facts the model extracts itself, in
three stages executed by the same model. All prompts below, including the instrument-based observation checklist, area mappings, and atomic conditions, were fixed before PAJ evaluation and retained unchanged for the additional-classroom replication. Stage~1 describes each photograph
once, independently of the criterion, and the descriptions serve every criterion of the
classroom.

\begin{pevepromptbox}{Stage 1: Per-Image Perception (excerpt)}
You are an observer of early childhood classroom environments. Describe the materials, displays, and records visible in the image objectively so that the description can be used for criterion-level scoring.

Return only valid JSON with the following structure. Do not return a score:
\begin{lstlisting}[style=promptjson]
{
  "image_id": "{image_id}",
  "description": "A detailed continuous Chinese description covering the spatial layout, main areas, objects, quantities, locations, states, label text, and corresponding relations.",
  "objects": ["key objects and materials"],
  "quality_indicators": ["visible facts relevant to assessment"]
}
\end{lstlisting}

\promptlabel{Observation requirements:}
\begin{promptitem}
\item Return JSON only.
\item The \ptok{description} field must be one continuous description.
\item \ptok{objects} and \ptok{quality_indicators} must be string arrays.
\item Describe visible facts only. Do not infer behavior, interest, or motivation outside the image.
\item If books are visible, describe their names, quantities, and types, including picture books, storybooks, informational books, science-related books, nursery-rhyme books, and mathematics books. If clear text or labels cannot be identified, state that books are present but their names, quantities, or types cannot be identified.
\item Describe the main functional area and the location of materials, including indoor or outdoor placement, whether materials are inside or outside the book area, and whether they are visible, reachable, or accessible to children.
\item For labels, describe the text, corresponding image or object, visible location, and confirmed number of distinct objects. Do not count the same object more than once.
\item Record picture books, informational books, nursery-rhyme books, and mathematics books separately, including readable names, access location, damage, age-related clues, and differences in content, style, or difficulty. State explicitly when information cannot be confirmed.
\item In the book area, separately record rugs, cushions, and seats. Books in other areas must also be described.
\item Describe writing tools, writing media, dedicated areas, writing or drawing themes, displayed children's writing, and displays or records in which teachers record children's words.
\item For mathematics materials, describe mathematical use and organization. Record whether blocks or countable objects are grouped, the number in each group, numeral--quantity matches, five-frames, ten-frames, dice patterns, and related structure. If the quantity or organization cannot be confirmed, state so.
\item Record the types, quantities, attributes, themes, and equipment characteristics of science materials.
\item Record science reference materials separately as pictures, posters, displays, books, charts, or photographs, together with their content and scientific use.
\end{promptitem}
\end{pevepromptbox}

Stage~2 assigns each description to one or more of the eight areas below and
collects descriptions from the areas mapped to the current criterion, producing
a criterion-relevant evidence context in place of the complete record.

\begin{pevepromptbox}{Stage 2: Domain-Aware Aggregation (excerpt)}
You are a functional-area classifier for early childhood classrooms. Based on the structured image description, select all relevant areas from the following list:
\begin{promptenum}
\item \textbf{Wall and indoor/outdoor displays (general print):} print labels, name signs, picture--print or word--object correspondence, and displayed text.
\item \textbf{Wall and indoor/outdoor displays (children's work):} children's crafts, drawings, emergent writing, and records.
\item \textbf{Reading/book area:} books, reading corners, book displays, and materials that support independent story reading. Books in any area are assigned to this category.
\item \textbf{Writing area:} writing tools, paper and other writing media, writing themes, teacher records of children's words, and children's writing.
\item \textbf{Mathematics area:} numeral posters, countable objects, pictorial or abstract numeral resources, counting books, number games, shapes, sorting, matching, comparison, and grouped quantity materials.
\item \textbf{Indoor natural materials:} indoor plants, natural objects, specimens, shells, stones, and records related to natural observation or concepts.
\item \textbf{Outdoor environment and outdoor natural materials:} outdoor spaces, plants, animals, and other natural materials.
\item \textbf{Science area:} science materials, books, pictures, posters, displays, charts, photographs, observation records, science themes, and activity evidence. Science materials in other functional areas are also assigned to this category.
\end{promptenum}

Classification represents evidence relevance and does not change the physical location. The \ptok{reasoning} must describe the main area and the location of relevant evidence, especially whether books or science materials are inside or outside their designated areas and whether the evidence is indoors or outdoors.

One image may belong to multiple areas. If it is unrelated to all areas, return an empty \ptok{areas} array. Area names must match the provided names exactly.

Return only valid JSON:
\begin{lstlisting}[style=promptjson]
{
  "areas": ["Reading/book area", "Science area"],
  "confidence": "high",
  "reasoning": "Evidence and physical location for each matched area"
}
\end{lstlisting}
\ptok{confidence} must be one of \ptok{high}, \ptok{medium}, or \ptok{low}.
\end{pevepromptbox}

Stage~3 evaluates the criterion against that aggregated text. Criteria with
conjunctive requirements are decomposed into atomic conditions whose conjunction
gives the decision.

\begin{pevepromptbox}[breakable=false]{Stage 3: Criterion-Conditioned Judgment (excerpt)}
\promptlabel{Criterion evaluated in this request:}
\begin{lstlisting}[style=promptjson]
- criterion_id=criterion_003; item_id=1; point_id=3.1; item=Print environment; criterion statement=Children can see at least two pictures paired with corresponding print labels.
\end{lstlisting}

\promptlabel{Atomic conditions:}
\begin{promptitem}
\item \ptok{A1}: Pictures with print labels are visible to children.
\item \ptok{A2}: The print labels correspond to the pictured content.
\item \ptok{A3}: At least two distinct pictures satisfy both visibility and picture--print correspondence.
\end{promptitem}

\promptlabel{Scoring expression:} \ptok{A1 AND A2 AND A3}\\
The expression evaluates to 1 if true and 0 otherwise.
\end{pevepromptbox}

\subsubsection{Matched Criterion Pairs}
\setpromptcolor{amber}

The two members of a loose--strict pair are scored in separate requests, in
randomized order, under a shared system prompt. Neither request reveals that the
criteria form a pair, so the strict decision cannot be inferred from the loose
one.

\begin{pevepromptbox}{System Prompt for Matched Pairs}
You are an early childhood classroom environment assessor. Determine whether the current criterion statement is satisfied from the complete classroom photographs.
\begin{promptenum}
\item Judge only whether the criterion statement is satisfied, including negative wording. The evidence explanation and reference examples are explanatory and cannot replace the criterion statement. Judge the statement itself, not whether the environment is generally good.
\item Consider all photographs and do not count the same object or display more than once across photographs.
\item Check the explicitly required quantities, categories, locations, accessibility, and use. Do not treat examples as additional mandatory conditions.
\item Use only information supported by the photographs. If the evidence is insufficient to confirm the statement, return 0 and state that the evidence is insufficient.
\item Return JSON only: \ptok{score} must be 0 or 1, \ptok{evidence} must be an array of supporting image identifiers, and \ptok{reason} must briefly explain the evidence and decision basis.
\end{promptenum}

\ptok{score=1} means that the criterion statement is satisfied. \ptok{score=0} means that the criterion statement is not satisfied or that the evidence is insufficient.
\end{pevepromptbox}

The two requests differ only in the criterion statement.

\begin{pevepromptbox}{Loose Member (C003)}
The following are all standardized photographs from the same classroom.\\
\promptlabel{Item:} Print environment\\
\promptlabel{Criterion statement:} Children can see at least two pictures paired with corresponding print labels.
\end{pevepromptbox}

\begin{pevepromptbox}{Strict Member (C006)}
The following are all standardized photographs from the same classroom.\\
\promptlabel{Item:} Print environment\\
\promptlabel{Criterion statement:} At least five pictures are paired with corresponding print labels, creating a print-rich environment.
\end{pevepromptbox}

\subsection{Evidence-Grounded Metrics}
\label{app:grounded-metrics}

For each of the $N=447$ diagnostic instances, let $E_i$ be the expert evidence set $E(c)$, $\hat E_i$ the deduplicated image identifiers the model cites under Full Images, $\hat y_i$ its Full Images decision, and $y_i$ the reference label. Identifiers outside the classroom record count as non-evidence.

\textbf{Evidence Precision} scores whether the cited images are expert evidence:
\begin{equation}
\mathrm{EP}=\frac{1}{N}\sum_{i=1}^{N}\mathrm{EP}_i,\qquad
\mathrm{EP}_i=\frac{|\hat E_i\cap E_i|}{\max(1,|\hat E_i|)}.
\end{equation}
Evidence Precision measures citation relevance, and Evidence Sufficiency measures the model's accuracy from the cited images alone.

\textbf{Evidence Sufficiency} re-scores each instance with the same model and the evidence-subset prompt of Oracle Images, supplying only the cited images and yielding $\tilde y_i$. Instances with empty citation sets count as incorrect for accuracy and contribute only a false negative to the reference class for Macro-F1.
\begin{equation}
\mathrm{Suff}=\frac{1}{N}\sum_{i=1}^{N}\mathbf{1}[\tilde y_i=y_i].
\end{equation}
Oracle Images applies the same protocol to $E_i$, so the two differ only in who selected the evidence; both are reported with Macro-F1, as for every input condition.

\textbf{Grounded Accuracy} credits a Full Images decision only when it is correct and at least half of its citations are expert evidence, following Acc@GQA of \citet{Xiao2024NExTGQA}:
\begin{equation}
\mathrm{GA}=\frac{1}{N}\sum_{i=1}^{N}\mathbf{1}\bigl[\hat y_i=y_i \wedge \mathrm{EP}_i\ge 0.5\bigr].
\end{equation}

Table~\ref{tab:grounded-evaluation} reports the three measures beside Full Images and Oracle Images. Evidence Precision and Grounded Accuracy are computed from the Full Images outputs, and Evidence Sufficiency places a model's own evidence beside the expert's with the model and prompt held fixed.

\begin{table}[htbp]
\centering
\caption{Evidence-grounded results (\%) of the 13 diagnostic models on the 447 diagnostic instances with expert evidence sets. EP: Evidence Precision; GA: Grounded Accuracy. Full Images and Oracle Images repeat Table~\ref{tab:controlled-evaluation} for reference. For Evidence Sufficiency, empty citation sets count as incorrect for accuracy and contribute only a false negative to the reference class for Macro-F1.}
\label{tab:grounded-evaluation}
\scriptsize
\setlength{\tabcolsep}{0pt}
\renewcommand{\arraystretch}{1.05}
\begin{tabular*}{\linewidth}{@{\extracolsep{\fill}}r D@{\hspace{4pt}}D@{\hspace{4pt}}D D@{\hspace{4pt}}D D@{\hspace{4pt}}D@{}}
\toprule
\multirow{2}{*}[-0.2ex]{\textbf{Model}} & \multicolumn{3}{c}{\textbf{Full Images}} & \multicolumn{2}{c}{\textbf{Evidence Sufficiency}} & \multicolumn{2}{c}{\textbf{Oracle Images}} \\
\cmidrule(lr){2-4}\cmidrule(lr){5-6}\cmidrule(l){7-8}
& Acc. & EP & GA & Acc. & M-F1 & Acc. & M-F1 \\
\midrule
\rowcolor{modelgroupblue}
\multicolumn{8}{c}{\scriptsize\textbf{Commercial Models}} \\
\addlinespace[0.5pt]
\cmidrule{1-8}
GPT-5.5~\citep{OpenAI2026GPT55} & 91.72 & 71.54 & 76.96 & 92.17 & 91.62 & 94.63 & 94.24 \\
Gemini 3.1 Pro~\citep{GoogleDeepMind2026Gemini31} & 88.81 & 66.67 & 72.26 & 85.46 & 88.93 & 92.62 & 92.12 \\
Qwen3.8-Max~\citep{Alibaba2026Qwen38Max} & 91.50 & 60.02 & 64.88 & 92.84 & 92.07 & 92.84 & 92.15 \\
\midrule
\rowcolor{modelgroupblue}
\multicolumn{8}{c}{\scriptsize\textbf{Open-weight Models}} \\
\addlinespace[0.5pt]
\cmidrule{1-8}
Qwen3.5-4B~\citep{QwenTeam2026Qwen35} & 70.47 & 38.37 & 30.65 & 69.80 & 70.98 & 75.17 & 73.02 \\
Qwen3.5-9B~\citep{QwenTeam2026Qwen35} & 72.93 & 38.62 & 30.87 & 67.34 & 64.27 & 73.83 & 68.34 \\
Qwen3.5-27B~\citep{QwenTeam2026Qwen35} & 88.14 & 59.42 & 61.52 & 88.14 & 87.36 & 89.26 & 88.25 \\
Qwen3.5-35B~\citep{QwenTeam2026Qwen35} & 76.96 & 55.17 & 50.78 & 78.75 & 79.72 & 85.23 & 83.22 \\
Qwen3.8-27B~\citep{QwenTeam2026Qwen38} & 88.14 & 71.33 & 72.48 & 88.14 & 87.22 & 88.59 & 87.54 \\
\cmidrule{1-8}
Gemma4-E4B~\citep{GemmaTeam2026Gemma4} & 67.11 & 30.13 & 26.85 & 55.93 & 65.78 & 71.81 & 69.66 \\
Gemma4-12B~\citep{GemmaTeam2026Gemma4} & 81.88 & 44.70 & 40.49 & 84.12 & 85.08 & 89.26 & 88.25 \\
Gemma4-26B~\citep{GemmaTeam2026Gemma4} & 85.68 & 31.40 & 30.20 & 76.06 & 77.79 & 87.47 & 86.48 \\
Gemma4-31B~\citep{GemmaTeam2026Gemma4} & 82.10 & 58.70 & 60.40 & 84.34 & 86.39 & 91.28 & 90.87 \\
\cmidrule{1-8}
GLM-4.6V-Flash~\citep{ZhipuAI2026GLM46V} & 59.73 & 7.53 & 5.59 & 27.74 & 25.54 & 73.60 & 73.40 \\
\bottomrule
\end{tabular*}
\end{table}

\subsection{Multilabel Error Attribution}
\label{app:error-analysis}

The annotation unit is a model--sample error pair. Annotators inspect each error in the Model-cited view of the annotation interface (Figure~\ref{fig:formal-annotation-interface}), which restricts the classroom record to the images the model cited, and assign each directly supported cause among Evidence Selection, Visual Understanding, Evidence Integration, Criterion Application, and Instruction Following. Evidence selection covers the identification of criterion-relevant views; visual understanding covers the interpretation of content within those views; evidence integration covers the consolidation of observations across views; criterion application covers the mapping from observed facts to the criterion decision; and instruction following covers adherence to the task and output specification. Visual-understanding errors arise when an object, attribute, or spatial relation is read incorrectly from the selected views; criterion-application errors arise one stage later, when the judgment does not follow from the observation. Because the types correspond to successive stages, attributing an error also localizes it within the assessment pipeline, which aggregate accuracy leaves unresolved. An attribution therefore predicts which stage-specific intervention will help, and the predictions hold on measurements that involve no annotation: expert-selected images add 10.52 Macro-F1 points on average to the three models whose errors concentrate at evidence selection against 1.78 to the four whose errors concentrate at criterion application, while explicit atomic conditions add 5.79 to the latter group (Appendix~\ref{app:cross-model-error}). Categories are independent: one error may receive several labels, while an upstream label does not imply downstream failure. Figure~\ref{fig:error-type-distribution} and Table~\ref{tab:cross-model-error} report each label's share of all assignments, and Table~\ref{tab:error-cooccurrence} reports pairwise label co-occurrence.

A second annotator independently re-annotated 100 errors to assess the reliability of the attribution. The first and second annotators assigned criterion application to 82\% and 79\%, respectively, with Cohen's $\kappa=0.65$ (95\% CI [0.43, 0.83]).

\section{Additional Analyses}
\label{app:additional-results}

\renewcommand{\thetable}{\thesection\arabic{table}}
\renewcommand{\thefigure}{\thesection\arabic{figure}}
\renewcommand{\theHtable}{\thesection.\arabic{table}}
\renewcommand{\theHfigure}{\thesection.\arabic{figure}}
\setcounter{table}{0}
\setcounter{figure}{0}

This section provides the complete class-specific results, evidence-complexity breakdowns, detailed error attribution, the full results under the diagnostic conditions, the size-matched control for the oracle evidence condition, the PAJ pipeline, and the loose--strict criterion pairs.

\subsection{Overall Performance}

\begin{table}[htbp]
\centering
\begin{minipage}[t]{\linewidth}
\vspace{0pt}
\centering
\captionof{table}{Classification results (\%) of 15 models on the full benchmark. Accuracy intervals are clustered by classroom. Onsite is agreement with onsite ratings; the photographic reference reaches 91.04\%. Satisfied F1 and Unsatisfied F1 underlie Figure~\ref{fig:class-f1-asymmetry}.}
\label{tab:classification-performance-full}
\tiny
\setlength{\tabcolsep}{0pt}
\renewcommand{\arraystretch}{1.05}
\begin{tabular*}{\linewidth}{@{\extracolsep{\fill}}rrcrrrr@{}}
\toprule
\textbf{Model} & \textbf{Acc.} & \textbf{95\% CI} & \textbf{Macro-F1} & \textbf{Satisfied F1} & \textbf{Unsatisfied F1} & \textbf{Onsite} \\
\midrule
\rowcolor{modelgroupblue}
\multicolumn{7}{c}{\scriptsize\textbf{Commercial Models}} \\
\addlinespace[0.5pt]
\cmidrule{1-7}
GPT-5.5 & 89.12 & [88.2, 90.0] & 88.75 & 90.78 & 86.71 & 80.53 \\
GPT-5.6 Sol & 87.57 & [86.5, 88.6] & 87.17 & 89.43 & 84.91 & 80.31 \\
Gemini 3.1 Pro & 85.36 & [84.5, 86.2] & 85.23 & 86.63 & 83.84 & 81.52 \\
Claude Sonnet 5 & 84.84 & [83.7, 86.0] & 84.69 & 86.19 & 83.19 & 80.19 \\
Qwen3.8-Max & 85.43 & [84.3, 86.6] & 85.01 & 87.50 & 82.53 & 80.56 \\
\midrule
\rowcolor{modelgroupblue}
\multicolumn{7}{c}{\scriptsize\textbf{Open-weight Models}} \\
\addlinespace[0.5pt]
\cmidrule{1-7}
Qwen3.5-4B & 77.89 & [76.8, 79.1] & 77.14 & 81.28 & 73.00 & 72.96 \\
Qwen3.5-9B & 72.20 & [71.0, 73.5] & 70.39 & 77.72 & 63.05 & 66.56 \\
Qwen3.5-27B & 78.20 & [77.1, 79.4] & 76.89 & 82.39 & 71.40 & 71.91 \\
Qwen3.5-35B & 76.48 & [75.4, 77.6] & 75.34 & 80.64 & 70.04 & 70.99 \\
Qwen3.8-27B & 83.77 & [82.7, 84.9] & 83.33 & 86.03 & 80.62 & 79.40 \\
\cmidrule{1-7}
Gemma4-E4B & 71.89 & [70.7, 73.1] & 71.43 & 67.81 & 75.05 & 72.29 \\
Gemma4-12B & 78.00 & [77.1, 78.9] & 77.58 & 80.64 & 74.53 & 73.60 \\
Gemma4-26B & 80.17 & [79.3, 81.1] & 79.95 & 82.06 & 77.84 & 76.60 \\
Gemma4-31B & 82.51 & [81.5, 83.5] & 82.42 & 83.70 & 81.14 & 80.25 \\
\cmidrule{1-7}
GLM-4.6V-Flash & 59.33 & [57.7, 61.0] & 59.20 & 56.91 & 61.50 & 59.67 \\
\bottomrule
\end{tabular*}
\end{minipage}
\end{table}

\begin{figure}[htbp]
\centering
\includegraphics[width=0.52\linewidth]{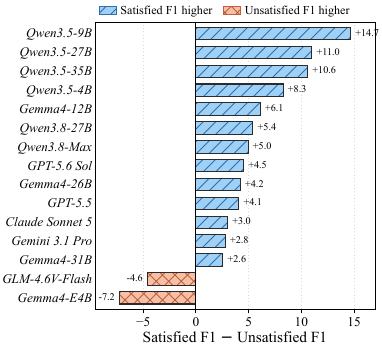}
\caption{Gap between Satisfied F1 and Unsatisfied F1 for the 15 models, sorted by the gap. Positive values indicate that a model establishes satisfaction more reliably than its absence. Table~\ref{tab:classification-performance-full} reports the underlying class scores.}
\label{fig:class-f1-asymmetry}
\end{figure}

\label{app:classification-uncertainty}
\textbf{Uncertainty and repeated runs.} Confidence intervals use classroom-cluster resampling, retaining all decisions from each sampled classroom. Differences between models or input conditions use paired resampling of the same classrooms. For GPT-5.5's 89.12\% accuracy, the classroom interval is [88.2, 90.0]; resampling the 43 kindergartens instead gives [87.95, 90.22].

Two API runs on 100 instances per model give decision agreement of 97\% for GPT-5.5, 94\% for Gemini 3.1 Pro, and 97\% for Qwen3.8-Max: 288/300 (96.00\%) overall. Their first/second-run accuracies are 90.00/91.00\%, 86.00/86.00\%, and 85.00/86.00\%, respectively, with sample standard deviations of 0.71, 0.00, and 0.71 percentage points. These checks describe variability across the two evaluated runs.

\subsection{Books and Reading}
\label{app:books}

Qwen3.5-9B, 27B, and 35B predict Satisfied for 86.82\%, 83.43\%, and 75.97\% of the 1,032 Books and Reading instances, against 40.31\% in the reference labels (Table~\ref{tab:books-criteria}). Two patterns carry their errors in the domain. The negatively worded criteria C007 and C008 hold in no classroom, and the three models score them as holding in 258, 242, and 237 of their 258 instances, 41.87\% to 48.69\% of their errors in the domain; Qwen3.5-27B, for example, concludes that the deficiency described in C007 does not hold and scores it 1. The strict criteria draw the same credit: C011, met in 10 classrooms, is credited in 101 to 104, and C012, met in 6, in 83 to 100, with rationales that grant every category more than three books while stating that the books in each category cannot be counted, the relaxation of Section~\ref{sec:error-analysis} that credits a condition the model cannot verify. Under the same instruction, GPT-5.5 reaches 91.67\% on the domain and Qwen3.8-27B 77.13\%.

\begin{table}[htbp]
\centering
\caption{Reference and predicted Satisfied counts over the 129 classrooms for each Books and Reading criterion, with accuracy (\%). The lower blocks compare request protocols on the same 76 diagnostic instances and report invalid-output rates.}
\label{tab:books-criteria}
\scriptsize
\setlength{\tabcolsep}{0pt}
\renewcommand{\arraystretch}{1.05}
\begin{tabular*}{\linewidth}{@{\extracolsep{\fill}}llr rr rr rr@{}}
\toprule
\multirow{2}{*}{\textbf{Criterion}} & \multirow{2}{*}{\textbf{Form}} & \multirow{2}{*}{\textbf{Reference}} & \multicolumn{2}{c}{\textbf{Qwen3.5-9B}} & \multicolumn{2}{c}{\textbf{Qwen3.5-27B}} & \multicolumn{2}{c}{\textbf{Qwen3.5-35B}} \\
\cmidrule(lr){4-5}\cmidrule(lr){6-7}\cmidrule(l){8-9}
 &  &  & Pred. & Acc. & Pred. & Acc. & Pred. & Acc. \\
\midrule
C007 & Absence & 0 & 129 & 0.00 & 121 & 6.20 & 121 & 6.20 \\
C008 & Absence & 0 & 129 & 0.00 & 121 & 6.20 & 116 & 10.08 \\
C009 & Threshold & 86 & 104 & 75.19 & 105 & 75.97 & 102 & 73.64 \\
C010 & Presence & 126 & 122 & 96.90 & 123 & 97.67 & 112 & 89.15 \\
C011 & Threshold & 10 & 104 & 27.13 & 101 & 29.46 & 101 & 29.46 \\
C012 & Conjunction & 6 & 100 & 25.58 & 83 & 38.76 & 89 & 35.66 \\
C013 & Threshold & 89 & 104 & 75.97 & 105 & 78.29 & 98 & 66.67 \\
C014 & Presence & 99 & 104 & 79.07 & 102 & 82.17 & 45 & 50.39 \\
\midrule
All &  & 416 & 896 & 47.48 & 861 & 51.84 & 784 & 45.16 \\
\midrule
\multicolumn{9}{l}{\textit{76 diagnostic instances}} \\
\multicolumn{2}{l}{One domain per request} & 35 & 76 & 46.05 & 72 & 51.32 & 72 & 40.79 \\
\multicolumn{2}{l}{One criterion per request} & 35 & 52 & 61.84 & 51 & 71.05 & 50 & 69.74 \\
\multicolumn{2}{l}{Atomic Criterion} & 35 & 32 & 85.53 & 26 & 80.26 & 29 & 89.47 \\
\midrule
\multicolumn{9}{l}{\textit{Invalid outputs (\%)}} \\
\multicolumn{2}{l}{Books and reading} &  &  & 0.00 &  & 0.00 &  & 0.00 \\
\multicolumn{2}{l}{Other domains} &  &  & 0.00 &  & 0.00 &  & 0.00 \\
\bottomrule
\end{tabular*}
\end{table}

The matched protocol comparison uses 76 Books and Reading instances, of which 35 (46.05\%) have Satisfied references. Qwen3.5-9B, 27B, and 35B predict Satisfied on 100.00\%, 94.74\%, and 94.74\% with domain-level requests. These shares fall to 68.42\%, 67.11\%, and 65.79\% with single-criterion requests, and explicit atomic conditions further improve accuracy (Table~\ref{tab:books-criteria}). Together with the rationales above, this shows sensitivity to criterion interpretation and request organization. Invalid-output and parsing-failure rates are 0.00\% in Books and Reading and all other domains for all four Qwen3.5 models. For Qwen3.5-4B, the counts are 0/1,032 and 0/5,418.

\Needspace{17\baselineskip}
\subsection{Evidence-Complexity Breakdown}
\label{app:evidence-complexity}

\begingroup
\setlength{\intextsep}{0pt}
\setlength{\columnsep}{10pt}
\setlength{\abovecaptionskip}{2pt}
\begin{wrapfigure}{r}{0.49\linewidth}
\centering
\includegraphics[width=\linewidth]{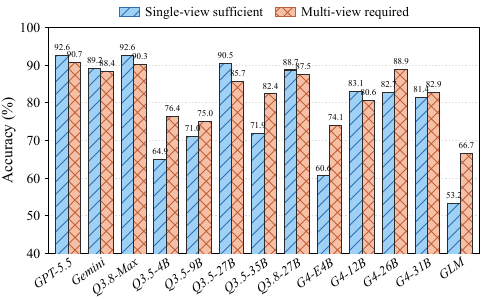}
\caption{Accuracy on instances that a single image settles and on instances that require complementary views. Table~\ref{tab:evidence-complexity-full} reports all metrics.}
\label{fig:evidence-complexity}
\end{wrapfigure}
\textbf{Most open-weight models do better when the evidence spans several views.} Of the diagnostic instances with sufficient evidence subsets, 231 are settled by one image and 216 require complementary views. Seven of the ten open-weight models are more accurate when the evidence spans several views, while the three commercial models are 0.75 to 2.36 points more accurate when one image suffices (Figure~\ref{fig:evidence-complexity}). Among the models profiled in Table~\ref{tab:cross-model-error}, the multi-view advantage is largest for GLM-4.6V-Flash, at 13.42 points, and Gemma4-26B, at 6.21, the two whose errors concentrate most heavily at evidence selection. Table~\ref{tab:evidence-complexity-full} reports accuracy and Macro-F1 on both groups of instances.
\par
\endgroup

\begin{table}[htbp]
\centering
\caption{Results (\%) on single-view sufficient and multi-view required diagnostic instances.}
\label{tab:evidence-complexity-full}
\scriptsize
\setlength{\tabcolsep}{0pt}
\renewcommand{\arraystretch}{1.05}
\begin{tabular*}{\linewidth}{@{\extracolsep{\fill}}r D@{\hspace{4pt}}D D@{\hspace{4pt}}D@{}}
\toprule
\multirow{2}{*}{\textbf{Model}} & \multicolumn{2}{c}{\textbf{Single-view sufficient}} & \multicolumn{2}{c}{\textbf{Multi-view required}} \\
\cmidrule(lr){2-3}\cmidrule(l){4-5}
& Acc. & M-F1 & Acc. & M-F1 \\
\midrule
\rowcolor{modelgroupblue}
\multicolumn{5}{c}{\scriptsize\textbf{Commercial Models}} \\
\addlinespace[0.5pt]
\cmidrule{1-5}
GPT-5.5~\citep{OpenAI2026GPT55} & 92.64 & 91.75 & 90.74 & 89.72 \\
Gemini 3.1 Pro~\citep{GoogleDeepMind2026Gemini31} & 89.18 & 88.65 & 88.43 & 87.74 \\
Qwen3.8-Max~\citep{Alibaba2026Qwen38Max} & 92.64 & 91.85 & 90.28 & 89.49 \\
\midrule
\rowcolor{modelgroupblue}
\multicolumn{5}{c}{\scriptsize\textbf{Open-weight Models}} \\
\addlinespace[0.5pt]
\cmidrule{1-5}
Qwen3.5-4B~\citep{QwenTeam2026Qwen35} & 64.94 & 59.59 & 76.39 & 72.30 \\
Qwen3.5-9B~\citep{QwenTeam2026Qwen35} & 71.00 & 64.31 & 75.00 & 69.75 \\
Qwen3.5-27B~\citep{QwenTeam2026Qwen35} & 90.48 & 89.60 & 85.65 & 84.22 \\
Qwen3.5-35B~\citep{QwenTeam2026Qwen35} & 71.86 & 65.69 & 82.41 & 79.92 \\
Qwen3.8-27B~\citep{QwenTeam2026Qwen38} & 88.74 & 87.50 & 87.50 & 86.42 \\
\cmidrule{1-5}
Gemma4-E4B~\citep{GemmaTeam2026Gemma4} & 60.61 & 60.42 & 74.07 & 73.85 \\
Gemma4-12B~\citep{GemmaTeam2026Gemma4} & 83.12 & 80.82 & 80.56 & 76.25 \\
Gemma4-26B~\citep{GemmaTeam2026Gemma4} & 82.68 & 81.39 & 88.89 & 87.82 \\
Gemma4-31B~\citep{GemmaTeam2026Gemma4} & 81.39 & 81.07 & 82.87 & 82.46 \\
\cmidrule{1-5}
GLM-4.6V-Flash~\citep{ZhipuAI2026GLM46V} & 53.25 & 43.73 & 66.67 & 62.76 \\
\bottomrule
\end{tabular*}
\end{table}

\subsection{Cross-Model Error Profiles}
\label{app:cross-model-error}

Two systems can reach comparable assessment quality through different processes, and the error profiles separate them. The intervention gains are consistent with these profiles: expert-selected images add 10.52 Macro-F1 points on average to the three models whose errors concentrate at evidence selection (Section~\ref{sec:controlled-diagnosis}), and explicit atomic conditions add 5.79 to the four whose errors concentrate at criterion application (Appendix~\ref{app:three-stage-assessment}). Gemini 3.1 Pro is distinguished by evidence integration at 20.6\%, the highest of any model, identifying cross-view consolidation as its characteristic failure mode.

\begin{table}[htbp]
\centering
\caption{Error type distribution (\%) of seven models on a shared 10-classroom subset. ES: evidence selection; VU: visual understanding; EI: evidence integration; CA: criterion application; IF: instruction following.}
\label{tab:cross-model-error}
\scriptsize
\setlength{\tabcolsep}{0pt}
\renewcommand{\arraystretch}{1.04}
\begin{tabular*}{0.82\textwidth}{@{\extracolsep{\fill}}rrrrrr@{}}
\toprule
\textbf{Model} & \textbf{ES} & \textbf{VU} & \textbf{EI} & \textbf{CA} & \textbf{IF} \\
\midrule
Gemini 3.1 Pro~\citep{GoogleDeepMind2026Gemini31} & 26.5 & 14.7 & 20.6 & 38.2 & 0.0 \\
\cmidrule{1-6}
Qwen3.5-9B~\citep{QwenTeam2026Qwen35} & 24.3 & 9.7 & 1.5 & 46.6 & 18.0 \\
Qwen3.5-27B~\citep{QwenTeam2026Qwen35} & 18.1 & 13.5 & 4.5 & 58.6 & 5.3 \\
Qwen3.8-27B~\citep{QwenTeam2026Qwen38} & 30.6 & 10.6 & 5.9 & 49.4 & 3.5 \\
\cmidrule{1-6}
Gemma4-12B~\citep{GemmaTeam2026Gemma4} & 42.4 & 15.2 & 4.8 & 37.6 & 0.0 \\
Gemma4-26B~\citep{GemmaTeam2026Gemma4} & 48.0 & 13.7 & 8.2 & 30.1 & 0.0 \\
\cmidrule{1-6}
GLM-4.6V-Flash~\citep{ZhipuAI2026GLM46V} & 57.9 & 5.9 & 2.5 & 26.7 & 6.9 \\
\bottomrule
\end{tabular*}
\end{table}

\subsection{Error-Label Co-occurrence}
\label{app:error-cooccurrence}

\begin{table}[htbp]
\centering
\caption{Pairwise co-occurrence (\%) of multilabel error causes for GPT-5.5.}
\label{tab:error-cooccurrence}
\scriptsize
\begin{tabular}{lrrrrr}
\toprule
& ES & VU & EI & CA & IF \\
\midrule
ES & 11.25 & 1.85 & 0.43 & 3.70 & 0.00 \\
VU & 1.85 & 19.94 & 0.71 & 8.12 & 0.00 \\
EI & 0.43 & 0.71 & 3.85 & 1.14 & 0.00 \\
CA & 3.70 & 8.12 & 1.14 & 80.06 & 0.14 \\
IF & 0.00 & 0.00 & 0.00 & 0.14 & 0.28 \\
\bottomrule
\end{tabular}
\end{table}

\subsection{Full Results under the Diagnostic Conditions}
\label{app:diagnostic-full-results}

Table~\ref{tab:controlled-evaluation} gives the accuracy and Macro-F1 values summarized in Figure~\ref{fig:stage-substitution}. Supplying the evidence images together with their facts gives the highest accuracy of any condition for nine of the ten open-weight models, 89--96\%, and up to 97.54\% for the commercial models.

\begin{table}[htbp]
\centering
\caption{Accuracy and Macro-F1 (\%) on the 447 diagnostic instances with expert evidence sets. Bracketed values are classroom-cluster 95\% confidence intervals for Macro-F1.}
\label{tab:controlled-evaluation}
\fontsize{6}{7.2}\selectfont
\setlength{\tabcolsep}{0pt}
\renewcommand{\arraystretch}{1.12}
\begin{tabular*}{\linewidth}{@{\extracolsep{\fill}}r*{5}{cc}@{}}
\toprule
\multirow{2}{*}{\textbf{Model}} & \multicolumn{2}{c}{\textbf{Full Images}} & \multicolumn{2}{c}{\textbf{Oracle Images}} & \multicolumn{2}{c}{\textbf{Oracle Images + Facts}} & \multicolumn{2}{c}{\textbf{Oracle Facts}} & \multicolumn{2}{c}{\textbf{Random Images}} \\
\cmidrule(lr){2-3}\cmidrule(lr){4-5}\cmidrule(lr){6-7}\cmidrule(lr){8-9}\cmidrule(l){10-11}
 & Acc. & M-F1 [95\% CI] & Acc. & M-F1 [95\% CI] & Acc. & M-F1 [95\% CI] & Acc. & M-F1 [95\% CI] & Acc. & M-F1 [95\% CI] \\
\midrule
GPT-5.5 & 91.72 & 90.76\,[88.4, 93.2] & 94.63 & 94.24\,[92.3, 96.0] & 97.54 & 97.33\,[95.0, 99.4] & 90.83 & 90.46\,[86.8, 93.6] & 42.95 & 42.69\,[38.3, 46.1] \\
Gemini 3.1 Pro & 88.81 & 88.21\,[85.7, 90.6] & 92.62 & 92.12\,[89.6, 94.6] & 94.63 & 94.18\,[91.4, 96.9] & 93.29 & 92.88\,[89.8, 95.7] & 38.70 & 37.69\,[34.3, 41.3] \\
Qwen3.8-Max & 91.50 & 90.70\,[88.0, 93.1] & 92.84 & 92.15\,[90.7, 93.8] & 97.09 & 96.88\,[95.0, 98.6] & 92.62 & 92.28\,[89.6, 94.9] & 46.09 & 45.95\,[43.3, 48.7] \\
Qwen3.5-4B & 70.47 & 65.68\,[62.5, 69.7] & 75.17 & 73.02\,[68.9, 76.7] & 91.05 & 90.21\,[88.1, 92.1] & 91.95 & 91.42\,[89.0, 93.8] & 46.98 & 44.42\,[40.3, 47.9] \\
Qwen3.5-9B & 72.93 & 66.96\,[62.4, 70.8] & 73.83 & 68.34\,[65.7, 70.9] & 93.51 & 92.99\,[91.1, 94.9] & 91.50 & 91.10\,[89.0, 93.2] & 42.06 & 41.76\,[37.4, 46.1] \\
Qwen3.5-27B & 88.14 & 87.01\,[85.7, 88.3] & 89.26 & 88.25\,[85.9, 90.6] & 95.53 & 95.23\,[93.7, 96.7] & 94.18 & 93.87\,[91.7, 95.7] & 41.61 & 40.14\,[37.6, 42.8] \\
Qwen3.5-35B & 76.96 & 72.84\,[70.3, 75.1] & 85.23 & 83.22\,[81.4, 84.8] & 93.96 & 93.54\,[91.1, 95.7] & 89.71 & 89.34\,[86.0, 92.6] & 44.07 & 43.80\,[39.2, 48.0] \\
Qwen3.8-27B & 88.14 & 86.97\,[84.8, 89.0] & 88.59 & 87.54\,[85.5, 89.6] & 95.75 & 95.46\,[92.9, 97.6] & 92.62 & 92.26\,[89.7, 94.9] & 42.51 & 41.06\,[36.4, 45.6] \\
Gemma4-E4B & 67.11 & 66.90\,[64.7, 69.1] & 71.81 & 69.66\,[67.1, 71.7] & 90.16 & 89.53\,[87.4, 91.5] & 89.04 & 88.44\,[85.7, 91.1] & 49.44 & 49.01\,[44.8, 52.7] \\
Gemma4-12B & 81.88 & 78.73\,[76.1, 81.8] & 89.26 & 88.25\,[86.3, 90.0] & 94.63 & 94.18\,[92.1, 96.3] & 94.18 & 93.82\,[92.1, 95.7] & 56.15 & 55.88\,[52.4, 59.5] \\
Gemma4-26B & 85.68 & 84.47\,[82.7, 86.2] & 87.47 & 86.48\,[83.6, 89.4] & 94.85 & 94.52\,[93.0, 96.2] & 92.62 & 92.18\,[89.9, 94.6] & 42.51 & 42.17\,[39.7, 44.9] \\
Gemma4-31B & 82.10 & 81.74\,[79.2, 84.2] & 91.28 & 90.87\,[88.6, 93.2] & 95.30 & 95.01\,[93.2, 96.9] & 94.41 & 94.06\,[91.5, 96.5] & 39.37 & 38.26\,[34.6, 41.8] \\
GLM-4.6V-Flash & 59.73 & 53.38\,[47.7, 56.8] & 73.60 & 73.40\,[70.9, 76.0] & 89.26 & 88.80\,[86.4, 91.1] & 86.35 & 85.83\,[83.0, 88.9] & 31.10 & 29.21\,[25.5, 33.1] \\
\bottomrule
\end{tabular*}
\end{table}

On the original 447 instances, Qwen3.5-4B minus GPT-5.5 under Oracle Facts is +0.96 Macro-F1 points (paired 95\% CI [$-$1.8, 4.2]). The matched label-blind comparison is reported in Table~\ref{tab:blind-facts}.

\subsection{Size-Matched Random-Subset Control}
\label{app:evidence-size-control}

Table~\ref{tab:evidence-size-control} places the minimum sufficient subsets of Appendix~\ref{app:evidence-validation} beside the complete record, the full evidence set, and a random subset of the same size.

\begin{table*}[htbp]
\centering
\caption{Accuracy (\%) under four visual input conditions on the 447 diagnostic instances with expert evidence sets. Random Images matches the image count of Minimum Images.}
\label{tab:evidence-size-control}
\scriptsize
\setlength{\tabcolsep}{0pt}
\renewcommand{\arraystretch}{1.06}
\begin{tabular*}{\textwidth}{@{\extracolsep{\fill}}rrrrr@{}}
\toprule
\textbf{Model} & \textbf{Full Images} & \textbf{Oracle Images} & \textbf{Minimum Images} & \textbf{Random Images} \\
\midrule
\rowcolor{modelgroupblue}
\multicolumn{5}{c}{\scriptsize\textbf{Commercial Models}} \\
\addlinespace[0.5pt]
\cmidrule{1-5}
GPT-5.5~\citep{OpenAI2026GPT55} & 91.72 & 94.63 & 92.39 & 42.95 \\
Gemini 3.1 Pro~\citep{GoogleDeepMind2026Gemini31} & 88.81 & 92.62 & 88.59 & 38.70 \\
Qwen3.8-Max~\citep{Alibaba2026Qwen38Max} & 91.50 & 92.84 & 90.16 & 46.09 \\
\midrule
\rowcolor{modelgroupblue}
\multicolumn{5}{c}{\scriptsize\textbf{Open-weight Models}} \\
\addlinespace[0.5pt]
\cmidrule{1-5}
Qwen3.5-4B~\citep{QwenTeam2026Qwen35} & 70.47 & 75.17 & 74.05 & 46.98 \\
Qwen3.5-9B~\citep{QwenTeam2026Qwen35} & 72.93 & 73.83 & 72.71 & 42.06 \\
Qwen3.5-27B~\citep{QwenTeam2026Qwen35} & 88.14 & 89.26 & 86.13 & 41.61 \\
Qwen3.5-35B~\citep{QwenTeam2026Qwen35} & 76.96 & 85.23 & 84.79 & 44.07 \\
Qwen3.8-27B~\citep{QwenTeam2026Qwen38} & 88.14 & 88.59 & 85.46 & 42.51 \\
\cmidrule{1-5}
Gemma4-E4B~\citep{GemmaTeam2026Gemma4} & 67.11 & 71.81 & 72.71 & 49.44 \\
Gemma4-12B~\citep{GemmaTeam2026Gemma4} & 81.88 & 89.26 & 87.47 & 56.15 \\
Gemma4-26B~\citep{GemmaTeam2026Gemma4} & 85.68 & 87.47 & 84.79 & 42.51 \\
Gemma4-31B~\citep{GemmaTeam2026Gemma4} & 82.10 & 91.28 & 86.58 & 39.37 \\
\cmidrule{1-5}
GLM-4.6V-Flash~\citep{ZhipuAI2026GLM46V} & 59.73 & 73.60 & 68.90 & 31.10 \\
\bottomrule
\end{tabular*}
\end{table*}

A minimum sufficient subset gives the thirteen models 82.67\% accuracy on average, close to the 85.05\% of the full evidence set and above the 80.40\% of the complete record. At the same image count, it exceeds a random subset for every model, by 23.27 to 49.89 points.

\subsection{PAJ Pipeline}
\label{app:three-stage-assessment}

The PAJ pipeline separates visual perception from criterion-conditioned judgment in three stages, all executed by the same model. Per-image perception generates structured visual facts for each classroom photograph independently, using the \ptok{image_id}, \ptok{description}, \ptok{objects}, and \ptok{quality_indicators} fields in Appendix~\ref{app:prompts}; it runs once per photograph, and its output is reused for every criterion. Domain-aware aggregation then selects the resulting facts through the eight area categories and each criterion's area mapping, so that the judgment stage receives a criterion-relevant textual evidence context in place of the complete image record. Criterion-conditioned judgment evaluates the criterion against this aggregated evidence and returns the Satisfied or Unsatisfied decision. Because the final stage operates on text produced by the model itself, the pipeline measures how far a model's own per-image perception carries it, and its comparison with the Oracle Facts condition of Table~\ref{tab:controlled-evaluation}, where the facts are expert-annotated, shows which models can supply that stage for themselves.

The original diagnostic results motivated the three-stage architecture. Domain experts derived the observation checklist, eight area categories, criterion-to-area mappings, and atomic conditions from ECQRS-EC and professional assessment practice. These components were fixed before PAJ evaluation and were not tuned to classroom records or model outputs. At evaluation time, all instance-specific facts are generated by the model.

\begin{table}[htbp]
\centering
\caption{Accuracy and Macro-F1 (\%) of PAJ and three comparison conditions on the 447 diagnostic instances with expert evidence sets. Full Images: direct single-criterion assessment from the complete classroom record, using the same one-criterion-per-request protocol as the PAJ comparisons; Atomic Criterion: the same input with the criterion decomposed into the atomic conditions and scoring expression of the PAJ judgment stage; Per-image Facts: the PAJ judgment stage applied to all of the model's own per-image facts, listed by image; PAJ: those facts selected by the criterion's area mapping before judgment.}
\label{tab:three-stage-assessment}
\scriptsize
\setlength{\tabcolsep}{0pt}
\renewcommand{\arraystretch}{1.05}
\begin{tabular*}{\linewidth}{@{\extracolsep{\fill}}r D@{\hspace{4pt}}D D@{\hspace{4pt}}D D@{\hspace{4pt}}D D@{\hspace{4pt}}D@{}}
\toprule
\multirow{2}{*}{\textbf{Model}} & \multicolumn{2}{c}{\textbf{Full Images}} & \multicolumn{2}{c}{\textbf{Atomic Criterion}} & \multicolumn{2}{c}{\textbf{Per-image Facts}} & \multicolumn{2}{c}{\textbf{PAJ}} \\
\cmidrule(lr){2-3}\cmidrule(lr){4-5}\cmidrule(lr){6-7}\cmidrule(l){8-9}
& Acc. & M-F1 & Acc. & M-F1 & Acc. & M-F1 & Acc. & M-F1 \\
\midrule
\rowcolor{modelgroupblue}
\multicolumn{9}{c}{\scriptsize\textbf{Commercial Models}} \\
\addlinespace[0.5pt]
\cmidrule{1-9}
GPT-5.5~\citep{OpenAI2026GPT55} & 91.72 & 90.76 & 91.50 & 91.04 & 89.48 & 88.67 & 89.71 & 89.16 \\
Gemini 3.1 Pro~\citep{GoogleDeepMind2026Gemini31} & 88.81 & 88.21 & 92.62 & 92.21 & 93.51 & 93.09 & 93.06 & 92.68 \\
Qwen3.8-Max~\citep{Alibaba2026Qwen38Max} & 91.50 & 90.70 & 90.60 & 90.23 & 91.27 & 90.85 & 91.95 & 91.46 \\
\midrule
\rowcolor{modelgroupblue}
\multicolumn{9}{c}{\scriptsize\textbf{Open-weight Models}} \\
\addlinespace[0.5pt]
\cmidrule{1-9}
Qwen3.5-4B~\citep{QwenTeam2026Qwen35} & 70.47 & 65.68 & 70.92 & 64.75 & 71.81 & 71.77 & 72.26 & 72.24 \\
Qwen3.5-9B~\citep{QwenTeam2026Qwen35} & 72.93 & 66.96 & 83.45 & 82.70 & 82.77 & 82.52 & 88.37 & 87.97 \\
Qwen3.5-27B~\citep{QwenTeam2026Qwen35} & 88.14 & 87.01 & 90.83 & 90.49 & 87.70 & 87.29 & 93.51 & 93.11 \\
Qwen3.5-35B~\citep{QwenTeam2026Qwen35} & 76.96 & 72.84 & 90.38 & 89.97 & 88.59 & 87.70 & 91.05 & 90.72 \\
Qwen3.8-27B~\citep{QwenTeam2026Qwen38} & 88.14 & 86.97 & 87.25 & 86.93 & 89.26 & 88.88 & 90.38 & 90.01 \\
\cmidrule{1-9}
Gemma4-E4B~\citep{GemmaTeam2026Gemma4} & 67.11 & 66.90 & 60.18 & 60.13 & 55.26 & 55.25 & 65.55 & 65.54 \\
Gemma4-12B~\citep{GemmaTeam2026Gemma4} & 81.88 & 78.73 & 80.54 & 80.20 & 83.45 & 83.06 & 84.56 & 84.34 \\
Gemma4-26B~\citep{GemmaTeam2026Gemma4} & 85.68 & 84.47 & 80.76 & 80.61 & 85.01 & 84.56 & 85.91 & 85.46 \\
Gemma4-31B~\citep{GemmaTeam2026Gemma4} & 82.10 & 81.74 & 83.89 & 82.79 & 86.13 & 85.79 & 88.14 & 87.73 \\
\cmidrule{1-9}
GLM-4.6V-Flash~\citep{ZhipuAI2026GLM46V} & 59.73 & 53.38 & 62.42 & 56.32 & 65.54 & 61.47 & 68.46 & 68.06 \\
\bottomrule
\end{tabular*}
\end{table}

\begingroup
\setlength{\intextsep}{0pt}
\setlength{\columnsep}{10pt}
\setlength{\abovecaptionskip}{2pt}
\begin{wrapfigure}{r}{0.49\linewidth}
\centering
\includegraphics[width=\linewidth]{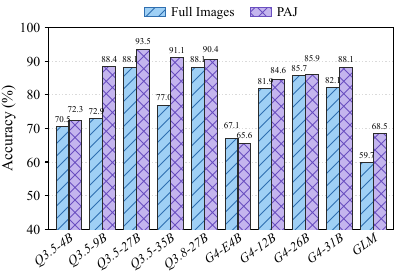}
\caption{Accuracy of Full Images and PAJ for the ten open-weight models on the original 447 diagnostic instances. Both conditions use one criterion per judgment request. Table~\ref{tab:three-stage-assessment} reports all thirteen models and the component comparisons.}
\label{fig:paj-diagnostic-accuracy}
\end{wrapfigure}
Figure~\ref{fig:paj-diagnostic-accuracy} shows the original diagnostic accuracy comparison. Two intermediate conditions separate the contributions of the pipeline's components (Table~\ref{tab:three-stage-assessment}). Atomic Criterion keeps the complete record as input but states each criterion through the atomic conditions and scoring expression of the PAJ judgment stage. Per-image Facts applies that judgment stage, unchanged, to all of the model's own per-image facts listed by image identifier, so it differs from PAJ only in domain-aware aggregation.

\textbf{Component contribution.} With identical atomic conditions, PAJ exceeds Atomic Criterion for twelve of thirteen models by 3.85 Macro-F1 points on average. This comparison isolates the contribution beyond criterion decomposition (Table~\ref{tab:three-stage-assessment}).

\textbf{Replication with unchanged prompts.} Ten additional classrooms are sampled from the 33 kindergartens outside the diagnostic subset, following the original rule: more than 60 photographs and at most one classroom per kindergarten. The unchanged pipeline evaluates all 500 instances (309 Satisfied, 191 Unsatisfied), with one criterion per judgment request for both PAJ and Full Images. PAJ improves Macro-F1 for twelve of thirteen models, with eight paired classroom-cluster 95\% intervals excluding zero (Table~\ref{tab:paj-replication}).

Replication gains are associated with diagnostic headroom, defined as Oracle Facts minus Full Images Macro-F1 on the original subset. Spearman's $\rho$ is 0.87 across all thirteen models and 0.72 among open-weight models.

\textbf{Strong-model behavior.} For GPT-5.5, PAJ changes diagnostic Macro-F1 by $-$1.61 points. Its Unsatisfied$\to$Satisfied errors decrease from 31 to 14, but Satisfied$\to$Unsatisfied errors increase from six to 32 (Table~\ref{tab:error-direction}).

\textbf{Inference cost.} For 96 photographs and 50 criteria, PAJ reduces image encodings from 4,800 to 96 relative to single-criterion Full Images, but increases requests and output tokens. Domain-level Full Images uses fewer requests and fewer input/output tokens than PAJ. Table~\ref{tab:paj-cost} reports both baselines and the cost of each stage.
\par
\endgroup

\subsection{Loose--Strict Criterion Pairs}
\label{app:criterion-pairs}

The evaluation comprises 12 criterion pairs over 15 unique criteria. All fifteen models are evaluated on the same 129 classrooms (1,548 classroom--pair instances). Each pair shares the same classroom record and varies requirements such as quantity, diversity, accessibility, or thematic specificity. Boundary pairs are those whose loose criterion is met and whose strict criterion is unmet, whereas control pairs share the same reference outcome. Models evaluate the two criteria independently in randomized order. Pair accuracy requires both predictions to match the reference labels. Boundary accuracy is computed on the boundary pairs. Logical violation rate measures predictions that meet the strict criterion while failing the loose one, evaluated on reference pairs consistent with the implication. Deficiency criteria are direction-aligned as in Section~\ref{sec:construction}, so met and unmet refer to the aligned classes. Qwen3.8-27B has the highest boundary accuracy, 37.72\%; the best commercial result is Claude Sonnet 5 at 37.52\%. Across the fifteen models, the largest upper 95\% confidence limit is 43.0\%.

\begin{table}[htbp]
\centering
\caption{Results (\%) and Cohen's $\kappa$ on twelve loose--strict criterion pairs. All models use the same 129 classrooms; Boundary Acc.\ intervals are clustered by classroom. Acc.\ and $\kappa$ use the 15 unique criteria; other metrics use classroom--pair instances.}
\label{tab:criterion-pairs}
\scriptsize
\setlength{\tabcolsep}{2.6pt}
\begin{adjustbox}{max width=\textwidth}
\begin{tabular}{rrrrrrrcr}
\toprule
\textbf{Model} & \textbf{Acc.} & \textbf{$\kappa$} & \textbf{Loose Acc.} & \textbf{Strict Acc.} & \textbf{Pair Acc.} & \textbf{Boundary Acc.} & \textbf{95\% CI} & \textbf{Violation Rate} \\
\midrule
GPT-5.5 & 80.52 & 0.6123 & 84.30 & 78.04 & 66.86 & 30.65 & [25.7, 35.6] & 0.00 \\
GPT-5.6 Sol & 80.10 & 0.6039 & 84.69 & 76.61 & 65.89 & 26.33 & [21.8, 30.9] & 0.06 \\
Gemini 3.1 Pro & 81.09 & 0.6226 & 81.65 & 81.85 & 66.09 & 28.29 & [23.8, 32.8] & 0.00 \\
Claude Sonnet 5 & 80.05 & 0.6018 & 80.30 & 81.27 & 65.89 & 37.52 & [32.0, 43.0] & 0.52 \\
Qwen3.8-Max & 81.76 & 0.6372 & 84.43 & 76.81 & 63.82 & 30.65 & [25.7, 35.8] & 0.00 \\
\cmidrule{1-9}
Qwen3.5-4B & 77.26 & 0.5459 & 80.56 & 76.94 & 61.50 & 27.31 & [22.4, 32.2] & 1.42 \\
Qwen3.5-9B & 74.47 & 0.4920 & 80.36 & 73.39 & 58.46 & 27.70 & [23.4, 32.0] & 3.81 \\
Qwen3.5-27B & 80.93 & 0.6187 & 84.04 & 78.49 & 64.73 & 34.58 & [29.5, 39.7] & 1.36 \\
Qwen3.5-35B & 79.69 & 0.5932 & 82.69 & 77.26 & 61.89 & 25.93 & [21.2, 30.9] & 0.06 \\
Qwen3.8-27B & 83.57 & 0.6723 & 85.53 & 81.78 & 69.25 & 37.72 & [32.8, 42.5] & 0.84 \\
\cmidrule{1-9}
Gemma4-E4B & 66.77 & 0.3362 & 64.02 & 71.83 & 42.18 & 29.47 & [25.0, 33.9] & 12.34 \\
Gemma4-12B & 76.90 & 0.5421 & 83.14 & 67.89 & 57.30 & 18.86 & [15.6, 22.2] & 0.45 \\
Gemma4-26B & 75.35 & 0.5102 & 81.85 & 69.70 & 58.40 & 27.11 & [22.9, 31.4] & 2.33 \\
Gemma4-31B & 78.29 & 0.5654 & 82.49 & 74.94 & 60.08 & 23.18 & [19.1, 27.2] & 1.10 \\
\cmidrule{1-9}
GLM-4.6V-Flash & 73.28 & 0.4636 & 74.87 & 75.00 & 53.94 & 21.02 & [16.9, 25.1] & 2.00 \\
\bottomrule
\end{tabular}
\end{adjustbox}
\end{table}

\textbf{Shared-fact boundary control.} On the 45 diagnostic boundary pairs, both Shared Facts and Shared Blind Facts improve mean boundary accuracy over Full Images, with paired confidence intervals excluding zero (Table~\ref{tab:boundary-by-input}). The identical input in the two judgment requests holds the factual evidence fixed; Appendix~\ref{app:evidence-annotation} describes its construction.

Two independent, label-blind reviewers each correctly judge 40/45 pairs (88.89\%) from Shared Facts, providing a human reference for the same-input model comparison. The same reviewers judge 38/45 and 39/45 correctly in a second round with Shared Blind Facts. This second round is a repeated evaluation, separate from the first-round human reference.

\textbf{Boundary improvement with PAJ.} PAJ improves boundary accuracy on both the original and additional classrooms. Table~\ref{tab:boundary-by-input} gives the original 45-pair comparison. On the 52 additional-classroom boundary pairs, mean accuracy rises from 29.14\% to 41.12\%, a paired gain of 11.98 points [9.3, 14.8]. Criterion relaxation nevertheless remains evident with fixed facts: accepting both criteria accounts for 76.06\% of Shared Blind Facts boundary errors.

\subsection{Supplementary Diagnostic Controls}
\label{app:supplementary-controls}

\subsubsection{Residual Errors under Oracle Facts}
\label{app:fact-residuals}

Oracle Facts change the dominant error direction: 77.36\% of errors are Satisfied$\to$Unsatisfied, whereas Full Images errors predominantly follow Unsatisfied$\to$Satisfied. Adding evidence images reduces the total error count by 28.09\%, supporting the complementary use of images and facts (Table~\ref{tab:error-direction}).

\begin{table}[htbp]
{
\centering
\caption{Errors by direction on the 447 diagnostic instances (164 Unsatisfied, 283 Satisfied). U$\to$S and S$\to$U denote errors against the criterion truth value. The aligned totals instead use met/unmet rating points: their first column credits an unmet point and their second withholds a met one.}
\label{tab:error-direction}
\scriptsize
\setlength{\tabcolsep}{0pt}
\renewcommand{\arraystretch}{1.05}
\begin{tabular*}{\textwidth}{@{\extracolsep{\fill}}r D@{\hspace{2pt}}D D@{\hspace{2pt}}D D@{\hspace{2pt}}D D@{\hspace{2pt}}D D@{\hspace{2pt}}D D@{\hspace{2pt}}D@{}}
\toprule
\multirow{3}{*}[-0.2ex]{\textbf{Model}} & \multicolumn{2}{c}{\multirow{2}{*}[-0.2ex]{\textbf{Full Images}}} & \multicolumn{6}{c}{\textbf{Oracle Evidence}} & \multicolumn{2}{c}{\multirow{2}{*}[-0.2ex]{\begin{tabular}{@{}c@{}}\textbf{Atomic}\\\textbf{Criterion}\end{tabular}}} & \multicolumn{2}{c}{\multirow{2}{*}[-0.2ex]{\textbf{PAJ}}} \\
\cmidrule(lr){4-9}
 &  &  & \multicolumn{2}{c}{\textbf{Images}} & \multicolumn{2}{c}{\textbf{Images + Facts}} & \multicolumn{2}{c}{\textbf{Facts}} &  &  &  &  \\
\cmidrule(lr){2-3}\cmidrule(lr){4-5}\cmidrule(lr){6-7}\cmidrule(lr){8-9}\cmidrule(lr){10-11}\cmidrule(l){12-13}
 & U$\to$S & S$\to$U & U$\to$S & S$\to$U & U$\to$S & S$\to$U & U$\to$S & S$\to$U & U$\to$S & S$\to$U & U$\to$S & S$\to$U \\
\midrule
\rowcolor{modelgroupblue}
\multicolumn{13}{c}{\scriptsize\textbf{Commercial Models}} \\
\addlinespace[0.5pt]
\cmidrule{1-13}
GPT-5.5 & 31 & 6 & 11 & 13 & 9 & 2 & 5 & 36 & 10 & 28 & 14 & 32 \\
Gemini 3.1 Pro & 16 & 34 & 13 & 20 & 15 & 9 & 9 & 21 & 8 & 25 & 7 & 24 \\
Qwen3.8-Max & 25 & 13 & 23 & 9 & 5 & 8 & 4 & 29 & 5 & 37 & 12 & 24 \\
\midrule
\rowcolor{modelgroupblue}
\multicolumn{13}{c}{\scriptsize\textbf{Open-weight Models}} \\
\addlinespace[0.5pt]
\cmidrule{1-13}
Qwen3.5-4B & 90 & 42 & 59 & 52 & 26 & 14 & 14 & 22 & 99 & 31 & 8 & 116 \\
Qwen3.5-9B & 96 & 25 & 92 & 25 & 16 & 13 & 7 & 31 & 24 & 50 & 7 & 45 \\
Qwen3.5-27B & 33 & 20 & 30 & 18 & 6 & 14 & 4 & 22 & 3 & 38 & 9 & 20 \\
Qwen3.5-35B & 79 & 24 & 51 & 15 & 11 & 16 & 5 & 41 & 7 & 36 & 3 & 37 \\
Qwen3.8-27B & 34 & 19 & 31 & 20 & 6 & 13 & 5 & 28 & 4 & 53 & 5 & 38 \\
\cmidrule{1-13}
Gemma4-E4B & 32 & 115 & 63 & 63 & 17 & 27 & 16 & 33 & 22 & 156 & 21 & 133 \\
Gemma4-12B & 67 & 14 & 30 & 18 & 15 & 9 & 8 & 18 & 13 & 74 & 2 & 67 \\
Gemma4-26B & 35 & 29 & 29 & 27 & 7 & 16 & 10 & 23 & 3 & 83 & 11 & 52 \\
Gemma4-31B & 12 & 68 & 7 & 32 & 5 & 16 & 7 & 18 & 33 & 39 & 8 & 45 \\
\cmidrule{1-13}
GLM-4.6V-Flash & 113 & 67 & 19 & 99 & 10 & 38 & 14 & 47 & 108 & 60 & 36 & 105 \\
\midrule
Total & 663 & 476 & 458 & 411 & 148 & 195 & 108 & 369 & 339 & 710 & 143 & 738 \\
Total, aligned & 263 & 876 & 219 & 650 & 128 & 215 & 94 & 383 & 110 & 939 & 133 & 748 \\
\bottomrule
\end{tabular*}
\par
}
\end{table}

\begingroup
\setlength{\intextsep}{0pt}
\setlength{\columnsep}{10pt}
\setlength{\abovecaptionskip}{2pt}
\setlength{\belowcaptionskip}{3pt}
\begin{wraptable}{r}{0.53\linewidth}
\centering
\caption{Label-blind review of Oracle Facts errors. Reviewers judge from the same facts as the model. Behavioral categories are assigned within the group where at least one reviewer recovers the reference. Rec.: original errors corrected by adding evidence images; newly introduced errors are excluded.}
\label{tab:residual-errors}
\scriptsize
\setlength{\tabcolsep}{0pt}
\renewcommand{\arraystretch}{1.05}
\begin{tabular*}{\linewidth}{@{\extracolsep{\fill}}l D@{\hspace{4pt}}D D@{\hspace{4pt}}D@{}}
\toprule
\multirow{2}{*}{\textbf{Review / behavior}} & \multicolumn{2}{c}{\textbf{GPT-5.5}} & \multicolumn{2}{c}{\textbf{Qwen3.5-9B}} \\
\cmidrule(lr){2-3}\cmidrule(l){4-5}
 & Errors & Rec. & Errors & Rec. \\
\midrule
Neither reviewer recovers reference & 3 & 3 & 1 & 1 \\
At least one recovers reference & 38 & 33 & 37 & 25 \\
\quad Evidence integration & 1 & 1 & 5 & 5 \\
\quad Relaxation & 4 & 1 & 6 & 2 \\
\quad Literal reading & 33 & 31 & 26 & 18 \\
\midrule
Total & 41 & 36 & 38 & 26 \\
\bottomrule
\end{tabular*}
\end{wraptable}
Two label-blind reviewers independently judge all 79 Oracle Facts errors from GPT-5.5 and Qwen3.5-9B, using the same facts as the models. At least one recovers the reference in 75 cases. Literal reading is the most common behavior in these cases: models require explicit confirmation of conditions that human reviewers judge satisfied from the same facts (Table~\ref{tab:residual-errors}).

Image access resolves many literal-reading errors, while substitutions between material categories can persist, as C025 illustrates.

\textbf{C025: substituting worksheets for books.} Qwen3.5-9B accepts teaching cards and worksheets as books in the mathematics area, although the facts explicitly state that no books are visible. Both label-blind reviewers judge Unsatisfied, matching the reference. The model's Satisfied prediction persists when images are added.

\textbf{C010: confirming accessibility.} The facts describe a reading corner with books on accessible shelves. GPT-5.5 requires explicit confirmation of a clear entrance and predicts Unsatisfied, while both reviewers judge Satisfied from the same facts. This difference persists when images are added.
\par
\endgroup

\subsubsection{Label-Blind Facts and Region Annotations}
\label{app:region-control}
\textbf{Label-blind facts.} Table~\ref{tab:blind-facts} compares three inputs on the same 135 instances. Blind Facts are written without access to reference labels or original evidence annotations (Appendix~\ref{app:evidence-annotation}). Qwen3.5-4B minus GPT-5.5 changes from $-$16.99 Macro-F1 points under Full Images to $-$3.94 [$-$7.0, $-$0.9] under Blind Facts. Label-blind facts therefore narrow the model gap while retaining a difference between the models. Commercial-model errors predominantly follow Satisfied$\to$Unsatisfied, as under the original Oracle Facts.

\begin{table}[htbp]
{
\centering
\caption{Macro-F1 (\%) on the same 135 instances under Full Images, original Oracle Facts, and label-blind facts (Blind Facts). Error counts are for Blind Facts. The open-weight spread is the highest minus lowest Macro-F1.}
\label{tab:blind-facts}
\scriptsize
\setlength{\tabcolsep}{0pt}
\renewcommand{\arraystretch}{1.05}
\begin{tabular*}{\linewidth}{@{\extracolsep{\fill}}r C{5em}C{5em}C{5em} D@{\hspace{4pt}}D@{}}
\toprule
\multirow{2}{*}{\textbf{Model}} & \multicolumn{3}{c}{\textbf{M-F1}} & \multicolumn{2}{c}{\textbf{Errors}} \\
\cmidrule(lr){2-4}\cmidrule(l){5-6}
 & Full Images & Oracle Facts & Blind Facts & U$\to$S & S$\to$U \\
\midrule
\rowcolor{modelgroupblue}
\multicolumn{6}{c}{\scriptsize\textbf{Commercial Models}} \\
\addlinespace[0.5pt]
\cmidrule{1-6}
GPT-5.5 & 82.05 & 82.90 & 90.93 & 3 & 9 \\
Gemini 3.1 Pro & 86.92 & 90.23 & 90.20 & 3 & 10 \\
Qwen3.8-Max & 83.68 & 88.04 & 90.23 & 2 & 11 \\
\midrule
\rowcolor{modelgroupblue}
\multicolumn{6}{c}{\scriptsize\textbf{Open-weight Models}} \\
\addlinespace[0.5pt]
\cmidrule{1-6}
Qwen3.5-4B & 65.06 & 88.53 & 87.00 & 8 & 9 \\
Qwen3.5-9B & 66.38 & 86.45 & 74.81 & 4 & 30 \\
Qwen3.5-27B & 73.71 & 88.73 & 91.63 & 4 & 7 \\
Qwen3.5-35B & 66.93 & 85.81 & 82.83 & 5 & 18 \\
Qwen3.8-27B & 74.41 & 87.27 & 91.63 & 4 & 7 \\
\cmidrule{1-6}
Gemma4-E4B & 60.73 & 87.31 & 88.73 & 3 & 12 \\
Gemma4-12B & 70.23 & 90.15 & 90.00 & 7 & 6 \\
Gemma4-26B & 71.41 & 88.64 & 93.83 & 5 & 3 \\
Gemma4-31B & 82.17 & 88.00 & 90.89 & 4 & 8 \\
\cmidrule{1-6}
GLM-4.6V-Flash & 55.58 & 79.93 & 87.39 & 12 & 4 \\
\midrule
Open-weight spread & 26.59 & 10.22 & 19.01 &  &  \\
4B $-$ GPT-5.5 & $-$16.99 & +5.63 & $-$3.94 &  &  \\
\bottomrule
\end{tabular*}
\par
}
\end{table}

\textbf{Region annotations.} Annotators mark criterion-relevant objects or regions in Oracle Images without seeing reference labels. The three conditions use the same 80 instances per model, stratified by domain, reference label, and single-view versus multi-view evidence. Region annotations do not produce a consistent improvement across model groups; the confidence intervals include zero (Table~\ref{tab:oracle-regions}).

\begin{table}[htbp]
{
\centering
\caption{Errors on the same 80 instances per model, stratified by domain, reference label, and evidence complexity. Images + Regions adds boxes around criterion-relevant content in the expert evidence images. Change is relative to Oracle Images, with 95\% confidence intervals.}
\label{tab:oracle-regions}
\scriptsize
\setlength{\tabcolsep}{0pt}
\renewcommand{\arraystretch}{1.05}
\begin{tabular*}{\linewidth}{@{\extracolsep{\fill}}r C{6em} C{10em}C{10em}C{10em}@{}}
\toprule
\multirow{2}{*}{\textbf{Model}} & \multirow{2}{*}{\textbf{Full Images}} & \multicolumn{3}{c}{\textbf{Oracle Evidence}} \\
\cmidrule(l){3-5}
 &  & \textbf{Images} & \textbf{Images + Regions} & \textbf{Images + Facts} \\
\midrule
\rowcolor{modelgroupblue}
\multicolumn{5}{c}{\scriptsize\textbf{Commercial Models}} \\
\addlinespace[0.5pt]
\cmidrule{1-5}
GPT-5.5 & 6 & 3 & 2 & 2 \\
Gemini 3.1 Pro & 9 & 2 & 1 & 3 \\
Qwen3.8-Max & 7 & 3 & 2 & 1 \\
\midrule
\rowcolor{modelgroupblue}
\multicolumn{5}{c}{\scriptsize\textbf{Open-weight Models}} \\
\addlinespace[0.5pt]
\cmidrule{1-5}
Qwen3.5-4B & 25 & 8 & 7 & 8 \\
Qwen3.5-9B & 21 & 5 & 7 & 2 \\
Qwen3.5-27B & 10 & 5 & 4 & 3 \\
Qwen3.5-35B & 18 & 5 & 5 & 2 \\
Qwen3.8-27B & 9 & 2 & 4 & 3 \\
\cmidrule{1-5}
Gemma4-E4B & 27 & 12 & 10 & 6 \\
Gemma4-12B & 14 & 7 & 6 & 2 \\
Gemma4-26B & 12 & 8 & 7 & 6 \\
Gemma4-31B & 17 & 2 & 2 & 4 \\
\cmidrule{1-5}
GLM-4.6V-Flash & 35 & 5 & 9 & 10 \\
\midrule
Commercial total & 22 & 8 & 5 & 6 \\
Commercial change (\%) &  &  & $-$37.5 [$-$83.3, 0.0] & $-$25.0 [$-$90.0, 75.0] \\
Open-weight total & 188 & 59 & 61 & 46 \\
Open-weight change (\%) &  &  & +3.4 [$-$18.2, 29.6] & $-$22.0 [$-$52.2, 25.0] \\
\bottomrule
\end{tabular*}
\par
}
\end{table}

\subsubsection{PAJ Replication and Cost}
Tables~\ref{tab:paj-replication} and~\ref{tab:paj-cost} give the model-level replication and inference costs discussed in Appendix~\ref{app:three-stage-assessment}. The replication covers all 500 instances in the additional classrooms; the original diagnostic gains cover the 447 instances with evidence sets.

\begin{table}[htbp]
{
\centering
\caption{PAJ with unchanged prompts on ten additional classrooms (500 instances). Both Full Images and PAJ judge one criterion per request. $\Delta$M-F1 is PAJ minus Full Images with paired classroom-cluster 95\% confidence intervals. Diagnostic gains use the original 447 instances with expert evidence sets.}
\label{tab:paj-replication}
\scriptsize
\setlength{\tabcolsep}{0pt}
\renewcommand{\arraystretch}{1.05}
\begin{tabular*}{\linewidth}{@{\extracolsep{\fill}}r D@{\hspace{4pt}}D D@{\hspace{4pt}}D c@{\hspace{6pt}}c@{}}
\toprule
\multirow{2}{*}{\textbf{Model}} & \multicolumn{2}{c}{\textbf{Full Images}} & \multicolumn{2}{c}{\textbf{PAJ}} & \multicolumn{2}{c}{\textbf{$\Delta$M-F1}} \\
\cmidrule(lr){2-3}\cmidrule(lr){4-5}\cmidrule(l){6-7}
 & Acc. & M-F1 & Acc. & M-F1 & Replication & Diagnostic \\
\midrule
\rowcolor{modelgroupblue}
\multicolumn{7}{c}{\scriptsize\textbf{Commercial Models}} \\
\addlinespace[0.5pt]
\cmidrule{1-7}
GPT-5.5 & 88.40 & 87.88 & 86.40 & 86.01 & $-$1.87 [$-$3.8, 0.1] & $-$1.61 [$-$4.7, 1.6] \\
Gemini 3.1 Pro & 85.60 & 85.40 & 87.20 & 87.00 & +1.60 [$-$1.7, 4.9] & +4.47 [0.8, 7.9] \\
Qwen3.8-Max & 85.20 & 84.66 & 85.00 & 84.69 & +0.03 [$-$3.5, 3.6] & +0.76 [$-$2.5, 3.8] \\
\midrule
\rowcolor{modelgroupblue}
\multicolumn{7}{c}{\scriptsize\textbf{Open-weight Models}} \\
\addlinespace[0.5pt]
\cmidrule{1-7}
Qwen3.5-4B & 60.40 & 49.54 & 71.20 & 71.07 & +21.53 [16.2, 26.8] & +6.56 [$-$0.2, 13.3] \\
Qwen3.5-9B & 59.80 & 48.89 & 80.60 & 80.57 & +31.67 [25.7, 37.3] & +21.01 [15.4, 26.7] \\
Qwen3.5-27B & 79.20 & 77.59 & 82.40 & 82.22 & +4.63 [1.3, 8.2] & +6.10 [5.0, 7.1] \\
Qwen3.5-35B & 65.60 & 60.48 & 80.20 & 79.86 & +19.38 [14.5, 24.1] & +17.87 [14.9, 23.1] \\
Qwen3.8-27B & 81.60 & 80.35 & 81.80 & 81.71 & +1.36 [$-$2.6, 5.2] & +3.04 [1.3, 4.8] \\
\cmidrule{1-7}
Gemma4-E4B & 63.60 & 63.57 & 71.40 & 71.22 & +7.65 [2.4, 13.5] & $-$1.36 [$-$4.8, 2.7] \\
Gemma4-12B & 73.20 & 70.47 & 79.40 & 79.27 & +8.80 [5.1, 12.8] & +5.61 [0.1, 10.5] \\
Gemma4-26B & 79.40 & 78.41 & 83.00 & 82.92 & +4.50 [0.3, 8.4] & +1.00 [$-$1.4, 3.3] \\
Gemma4-31B & 77.40 & 77.40 & 81.60 & 81.44 & +4.05 [$-$2.5, 10.5] & +5.99 [3.4, 8.8] \\
\cmidrule{1-7}
GLM-4.6V-Flash & 65.00 & 63.91 & 68.80 & 68.66 & +4.75 [0.4, 9.3] & +14.68 [9.2, 21.8] \\
\midrule
Open-weight mean & 70.52 & 67.06 & 78.04 & 77.89 & +10.83 & +8.05 \\
All-model mean gain & & & & & +8.31 & +6.47 \\
\bottomrule
\end{tabular*}
\par
}
\end{table}

\begin{table}[!htb]
{
\centering
\caption{Inference cost for a classroom with 96 photographs and 50 criteria. Images counts image encodings across requests. Tokens are in thousands (K). PAJ totals include all three stages.}
\label{tab:paj-cost}
\scriptsize
\setlength{\tabcolsep}{0pt}
\renewcommand{\arraystretch}{1.05}
\begin{tabular*}{0.92\linewidth}{@{\extracolsep{\fill}}l rr C{3.8em}C{6em} C{3.8em}C{6em}@{}}
\toprule
\multirow{2}{*}{\textbf{Protocol}} & \multirow{2}{*}{\textbf{Requests}} & \multirow{2}{*}{\textbf{Images}} & \multicolumn{2}{c}{\textbf{Input tokens (K)}} & \multicolumn{2}{c}{\textbf{Output tokens (K)}} \\
\cmidrule(lr){4-5}\cmidrule(l){6-7}
 &  &  & GPT-5.5 & Qwen3.8-27B & GPT-5.5 & Qwen3.8-27B \\
\midrule
Full Images, one domain per request & 6 & 576 & 543.5 & 458.0 & 11.6 & 9.1 \\
Full Images, one criterion per request & 50 & 4,800 & 4,508.3 & 3,796.9 & 29.2 & 13.2 \\
PAJ & 242 & 96 & 2,623.2 & 821.7 & 243.1 & 79.7 \\
\quad Perceive & 96 & 96 & 156.9 & 135.3 & 146.0 & 40.2 \\
\quad Aggregate & 96 & --- & 157.7 & 79.4 & 57.4 & 16.7 \\
\quad Judge & 50 & --- & 2,308.6 & 607.0 & 39.7 & 22.8 \\
\bottomrule
\end{tabular*}
\par
}
\end{table}

\subsubsection{Boundary Results with Shared Facts}
Table~\ref{tab:boundary-by-input} reports the identical-fact controls from Appendix~\ref{app:criterion-pairs}, including results by requirement type. Both criterion judgments must be correct for a pair to count as correct.

\begin{table}[!htb]
{
\centering
\begin{minipage}{\linewidth}
\centering
\captionof{table}{Boundary accuracy (\%) on the same 45 pairs in ten diagnostic classrooms. Shared Facts and Shared Blind Facts supply identical merged facts to both criterion requests. Means are over thirteen models; intervals and gains use paired classroom resampling. Human scores are averages of two label-blind reviewers: Shared Facts is their first round, Shared Blind Facts their second.}
\label{tab:boundary-by-input}
\scriptsize
\setlength{\tabcolsep}{0pt}
\renewcommand{\arraystretch}{1.05}
\begin{tabular*}{\linewidth}{@{\extracolsep{\fill}}r C{8em}C{8em}C{8em}C{8em}@{}}
\toprule
\textbf{Model} & \textbf{Full Images} & \textbf{Shared Facts} & \begin{tabular}[t]{@{}c@{}}\textbf{Shared}\\\textbf{Blind Facts}\end{tabular} & \textbf{PAJ} \\
\midrule
\rowcolor{modelgroupblue}
\multicolumn{5}{c}{\scriptsize\textbf{Commercial Models}} \\
\addlinespace[0.5pt]
\cmidrule{1-5}
GPT-5.5 & 31.11 & 35.56 & 31.11 & 31.11 \\
Gemini 3.1 Pro & 42.22 & 26.67 & 42.22 & 26.67 \\
Qwen3.8-Max & 42.22 & 46.67 & 44.44 & 53.33 \\
\midrule
\rowcolor{modelgroupblue}
\multicolumn{5}{c}{\scriptsize\textbf{Open-weight Models}} \\
\addlinespace[0.5pt]
\cmidrule{1-5}
Qwen3.5-4B & 28.89 & 26.67 & 15.56 & 37.78 \\
Qwen3.5-9B & 35.56 & 40.00 & 40.00 & 40.00 \\
Qwen3.5-27B & 37.78 & 40.00 & 40.00 & 40.00 \\
Qwen3.5-35B & 26.67 & 42.22 & 55.56 & 37.78 \\
Qwen3.8-27B & 37.78 & 40.00 & 40.00 & 62.22 \\
\cmidrule{1-5}
Gemma4-E4B & 35.56 & 31.11 & 31.11 & 28.89 \\
Gemma4-12B & 17.78 & 46.67 & 42.22 & 42.22 \\
Gemma4-26B & 35.56 & 44.44 & 40.00 & 68.89 \\
Gemma4-31B & 28.89 & 35.56 & 40.00 & 60.00 \\
\cmidrule{1-5}
GLM-4.6V-Flash & 33.33 & 46.67 & 48.89 & 22.22 \\
\midrule
Mean & 33.33 & 38.63 & 39.32 & 42.39 \\
95\% CI & [24.1, 41.9] & [28.8, 46.7] & [29.0, 48.8] & [33.4, 51.6] \\
Human reviewers & --- & 88.89 & 85.56 & --- \\
\midrule
\multicolumn{5}{l}{\textit{Mean by requirement}} \\
Quantity & 10.77 & 13.85 & 7.69 & 23.08 \\
Diversity, accessibility & 49.39 & 63.16 & 64.37 & 48.18 \\
Thematic specificity & 24.18 & 22.34 & 24.18 & 41.76 \\
\midrule
Paired gain vs. Full & --- & +5.30 [0.7, 9.5] & +5.98 [2.2, 10.4] & +9.06 [3.0, 14.5] \\
\bottomrule
\end{tabular*}
\end{minipage}
\par
}
\end{table}

\section{Limitations and Broader Impact}
\label{app:limitations-impact}

\subsection{Limitations}
\label{app:limitations}

\pevesc{} instantiates the rating points of ECQRS-EC that can be decided from
photographs, covering six domains of the classroom environment. Rating points that require observing teacher--child interaction lie outside a
photographic protocol by design, and for the rating points it covers, the labels agree with
onsite ratings at $\kappa$ above 0.70 in every educational domain (Appendix~\ref{app:onsite}). The current release instantiates
the protocol for one instrument; the construction procedure, criterion
operationalization, and annotation schema are instrument-agnostic, so extending the
benchmark to further instruments, age groups, and regions follows the same procedure,
and as models advance the diagnostic annotations continue to locate the stage at which
they fail.

\Needspace{6\baselineskip}
\subsection{Broader Impact}
\label{app:broader_impact}

\pevesc{} is intended to support research on multimodal models for
evidence-grounded assessment of preschool educational environments. By providing
criterion-level reference labels, evidence images, and structured visual
facts, the benchmark may facilitate more systematic evaluation of visual
grounding, evidence selection, and criterion application in educational
settings. These resources may also support future research on multimodal
evaluation and AI-assisted preschool educational assessment.

At the same time, we recognize potential risks associated with applying
multimodal models to educational environments. \pevesc{} is designed as a
research benchmark and should not be used to replace professional assessors
or serve as the sole basis for high-stakes decisions concerning teachers,
children, or educational institutions. Because the dataset contains
photographs of real classroom environments, inappropriate use or
re-identification of individuals or institutions could raise privacy
concerns. We therefore anonymize kindergarten identities, obscure personal names,
kindergarten names, photographs of children, and other privacy-sensitive content
wherever they appear, and will release the full set of photographs under controlled access. Users
are expected to follow applicable privacy and data-protection requirements when
using or extending the benchmark.

We also acknowledge the computational resources required to evaluate
large-scale vision-language models. By providing standardized evaluation
data, annotations, and evaluation procedures, we aim to reduce duplicated
data curation and evaluation efforts and facilitate more reproducible
research.

\section{Case Studies Across Educational Domains}
\label{app:case-studies}

\renewcommand{\thetable}{\thesection\arabic{table}}
\renewcommand{\thefigure}{\thesection\arabic{figure}}
\renewcommand{\theHtable}{\thesection.\arabic{table}}
\renewcommand{\theHfigure}{\thesection.\arabic{figure}}
\setcounter{table}{0}
\setcounter{figure}{0}

\begin{figure}[htbp]
\centering
\includegraphics[page=1,width=\textwidth]{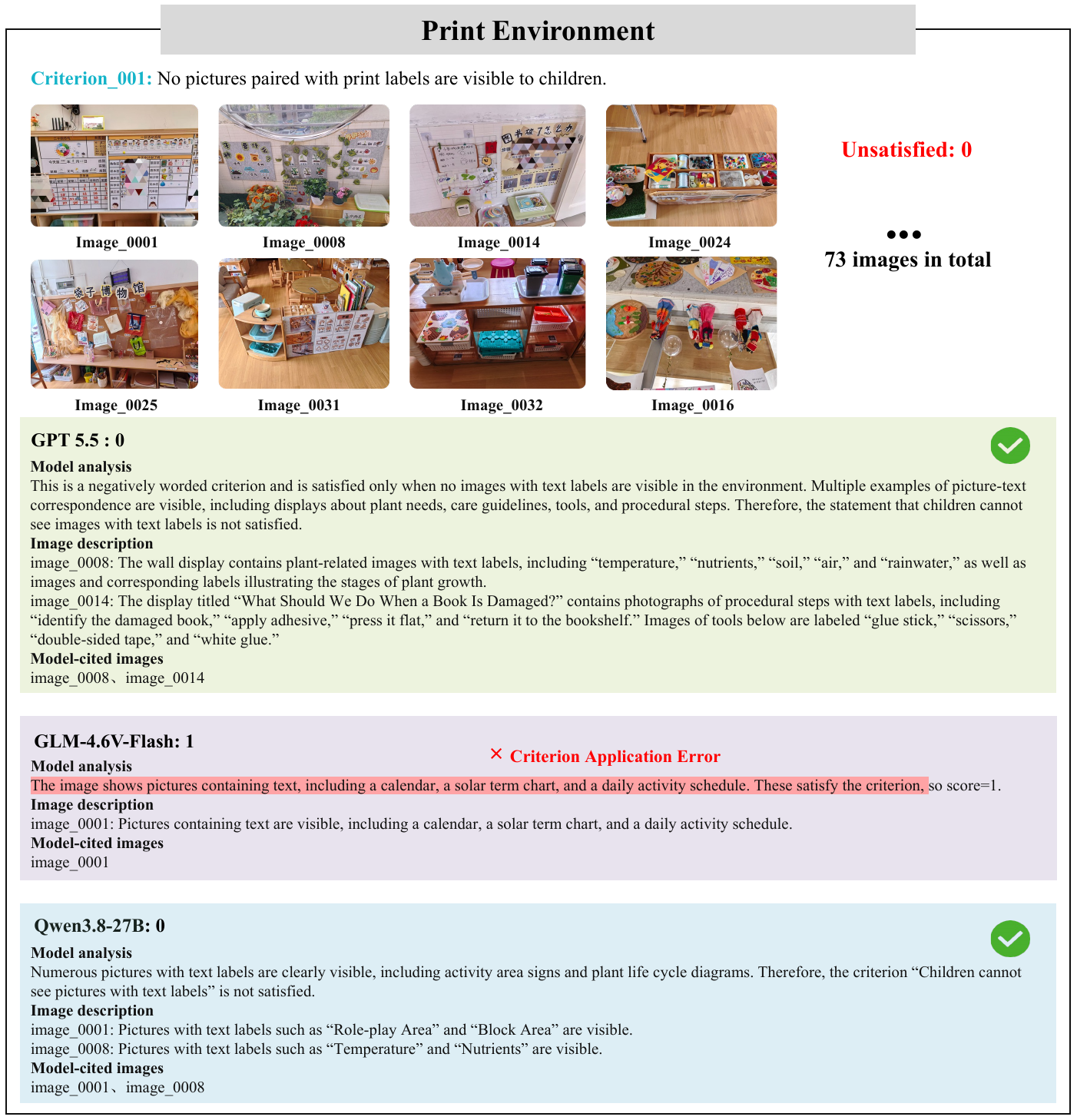}
\caption{Print Environment. A negatively worded criterion on a 73-image record.}
\label{fig:case-print}
\end{figure}

Figures~\ref{fig:case-print}--\ref{fig:case-science} show one complete assessment per educational domain, so that a reader can inspect what the scored quantities summarize. Each figure states the domain, the criterion, and the size of the classroom record from which the decision had to be made, and displays a sample of that record together with the expert reference label. Below the record, three models are shown side by side: GPT-5.5, GLM-4.6V-Flash, and Qwen3.8-27B. Each panel reproduces the model's decision, the justification it wrote, the facts it reported reading from individual images, and the images it cited. Decisions that disagree with the reference are marked with the error types attributed to them under the scheme of Appendix~\ref{app:error-analysis}, and the span of the justification that departs from the criterion is highlighted. The same three models appear in every figure, so their behavior can be followed across all six domains.

Each record holds 62 to 102 images, from which a model must locate the views that bear on the criterion. Across the eighteen model decisions shown, fourteen disagree with the reference, and eleven of those report Satisfied where the reference reports Unsatisfied, the direction documented in Section~\ref{sec:error-analysis}. Criterion application is the most frequent attribution, and three figures show, in the model's own words, the three forms of relaxation named in Section~\ref{sec:error-analysis}. In Figure~\ref{fig:case-books}, GPT-5.5 opens by substituting the threshold of a lower rating point for the one it was given and then credits the criterion while stating that the individual titles cannot be verified. In Figure~\ref{fig:case-science}, GPT-5.5 counts an outdoor planting garden, a natural-material rack, and an aquarium as science materials, and all three models credit the classroom. In Figure~\ref{fig:case-natural}, the criterion requires a display that connects close observation of natural objects with children's drawings, and GPT-5.5 writes that the images do not show children drawing before reporting Satisfied, crediting a relation it states it cannot verify.

The remaining figures separate the failure modes that a single agreement rate would merge. Figure~\ref{fig:case-print} states a negatively worded criterion, satisfied only when no labeled picture is visible; GLM-4.6V-Flash reports the labeled pictures it finds and credits the criterion on that basis, which is criterion relaxation applied to a negation. Figure~\ref{fig:case-emergent} is the one case whose reference label is Satisfied, and all three models miss it: each reports that no relevant content was observed, none cites an image, and every error is attributed to evidence selection. This case places the rarer direction of error at the stage of finding the evidence, earlier than the criterion relaxation behind the common one. Figure~\ref{fig:case-math} carries four attributions across three models, including the evidence integration error that arises when a model assembles a verdict from images that individually support none of the required conditions.

\begin{figure}[p]
\centering
\includegraphics[page=2,width=\textwidth]{figures/case_studies.pdf}
\caption{Books and Reading. A criterion whose threshold GPT-5.5 replaces with that of a lower rating point.}
\label{fig:case-books}
\end{figure}

\begin{figure}[p]
\centering
\includegraphics[page=3,width=\textwidth]{figures/case_studies.pdf}
\caption{Emergent Writing. The one Satisfied reference label among the six cases, missed by all three models.}
\label{fig:case-emergent}
\end{figure}

\begin{figure}[p]
\centering
\includegraphics[page=4,width=\textwidth]{figures/case_studies.pdf}
\caption{Mathematics. A conjunctive criterion on which all three models report Satisfied.}
\label{fig:case-math}
\end{figure}

\begin{figure}[p]
\centering
\includegraphics[page=5,width=\textwidth]{figures/case_studies.pdf}
\caption{Natural Materials. GPT-5.5 states the unmet condition and credits the criterion regardless.}
\label{fig:case-natural}
\end{figure}

\begin{figure}[p]
\centering
\includegraphics[page=6,width=\textwidth]{figures/case_studies.pdf}
\caption{Natural Science. GPT-5.5 counts gardens and an aquarium as science materials; all three models credit the criterion.}
\label{fig:case-science}
\end{figure}